\documentclass[10pt,letterpaper]{article}
\usepackage[letterpaper,textwidth=450pt,textheight=666pt,top=0.87in,footskip=32pt]{geometry}
\usepackage[utf8]{inputenc}
\usepackage{anyfontsize}
\usepackage{times,amsmath,amssymb,bm,graphicx,booktabs,tabularx,array,multirow}
\usepackage{microtype,enumitem,caption,titlesec,xcolor,xurl}
\usepackage[round,authoryear]{natbib}
\usepackage[hidelinks]{hyperref}
\hypersetup{pdftitle={Structured Voxel Diffusion for 3D Generation},
pdfauthor={Yizhao Xu, Hongyuan Zhu, Diedong Feng, Caiyun Liu, Keyu Chen, Tianfu Wang, Zechen Li, Sicheng Xu, Jiaolong Yang, Nicholas Jing Yuan, Shengli Sun, Qi Zhang},
pdfsubject={GRAVER},bookmarksnumbered=true}
\graphicspath{{figures/}}
\definecolor{heading}{RGB}{21,33,46}
\newcommand{\headfont}{\color{heading}\bfseries}
\titleformat{\section}{\headfont\fontsize{14}{16}\selectfont}{\thesection}{.7em}{}
\titleformat{\subsection}{\headfont\fontsize{11.5}{13.5}\selectfont}{\thesubsection}{.7em}{}
\titlespacing*{\section}{0pt}{12pt plus 2pt minus 2pt}{6pt}
\titlespacing*{\subsection}{0pt}{9pt plus 2pt minus 1pt}{3pt}
\setlist{leftmargin=1.7em,topsep=3pt,itemsep=4pt,parsep=0pt}
\renewcommand{\arraystretch}{1.14}
\newcommand{\aff}[1]{\textsuperscript{#1}}
\newcommand{\B}{\mathcal B}
\newcommand{\Lcal}{\mathcal L}
\newcommand{\ones}{\mathbf{1}}
\newcommand{\eps}{\epsilon}
\newcommand{\MSE}{\mathrm{MSE}_{\mathrm{mc}}}
\newcommand{\figcap}[2]{\captionof{figure}{#2}\label{fig#1}}
\newcommand{\tabcap}[2]{\captionof{table}{#2}\label{tab#1}}
\newcommand{\displaygaps}{%
\setlength{\abovedisplayskip}{5pt plus 1pt minus 1pt}%
\setlength{\belowdisplayskip}{5pt plus 1pt minus 1pt}%
\setlength{\abovedisplayshortskip}{3pt}%
\setlength{\belowdisplayshortskip}{3pt}}
\newcommand{\papertext}{\fontsize{10.15}{12.0}\selectfont\displaygaps}
\begin{document}
\papertext
\pdfbookmark[0]{Structured Voxel Diffusion for 3D Generation}{paper}
\begin{center}
{\headfont\fontsize{22}{26}\selectfont Structured Voxel Diffusion for 3D Generation\par}
\vspace{12pt}
{\bfseries\fontsize{11.3}{15.8}\selectfont
Yizhao Xu\aff{1,2,*}\quad Hongyuan Zhu\aff{2}\quad Diedong Feng\aff{5,*}\quad Caiyun Liu\aff{1}\\
Keyu Chen\aff{1}\quad Tianfu Wang\aff{4}\quad Zechen Li\aff{2}\quad Sicheng Xu\aff{3}\\
Jiaolong Yang\aff{3}\quad Nicholas Jing Yuan\aff{2}\quad Shengli Sun\aff{1}\quad Qi Zhang\aff{2}\par}
\vspace{4pt}
{\fontsize{10}{13.5}\selectfont
\aff{1}Peking University\qquad \aff{2}Microsoft AI\qquad \aff{3}Microsoft Research\qquad \aff{4}HKUST(GZ)\\
\aff{5}University of Electronic Science and Technology of China\par}
\end{center}
\begingroup\renewcommand{\thefootnote}{\fnsymbol{footnote}}
\footnotetext[1]{Work done during an internship at Microsoft.}\endgroup
\vspace{11pt}
\begin{center}
{\headfont\large Abstract\par}
\vspace{3pt}
\begin{minipage}{.94\linewidth}
\fontsize{10.6}{13.7}\selectfont
Recent 3D generative models often rely on multiview intermediates or learned latent representations, separating the generated variables from the final geometry. We introduce GRAVER, an image-conditioned framework that combines compact latent modeling of coarse structure with direct generation of fine geometry in an explicit sparse representation. Direct high-resolution geometric generation is challenging because volumetric cost grows cubically while the surface signal is highly sparse. GRAVER addresses this challenge with a staged block-UDF formulation that predicts (i) active blocks on a global grid, (ii) local surface-support masks within those blocks, and (iii) fine unsigned distance values only near the predicted support. The first two stages organize sparse structure, whereas the final stage predicts explicit UDF values without a geometry autoencoder. This decomposition concentrates computation near surfaces, accommodates open and non-watertight geometry, and reconstructs meshes through sparse marching cubes. The same spatially indexed representation also enables native local editing by preserving selected support and UDF values, and supports a preliminary adaptation to blockwise PBR prediction. Experiments show competitive image--shape alignment, validate the support-conditioned fine-UDF design, and demonstrate strong preservation of fixed regions during editing.
\end{minipage}
\end{center}
\vspace{12pt}
\begin{minipage}{\linewidth}
\centering
\includegraphics[width=\linewidth]{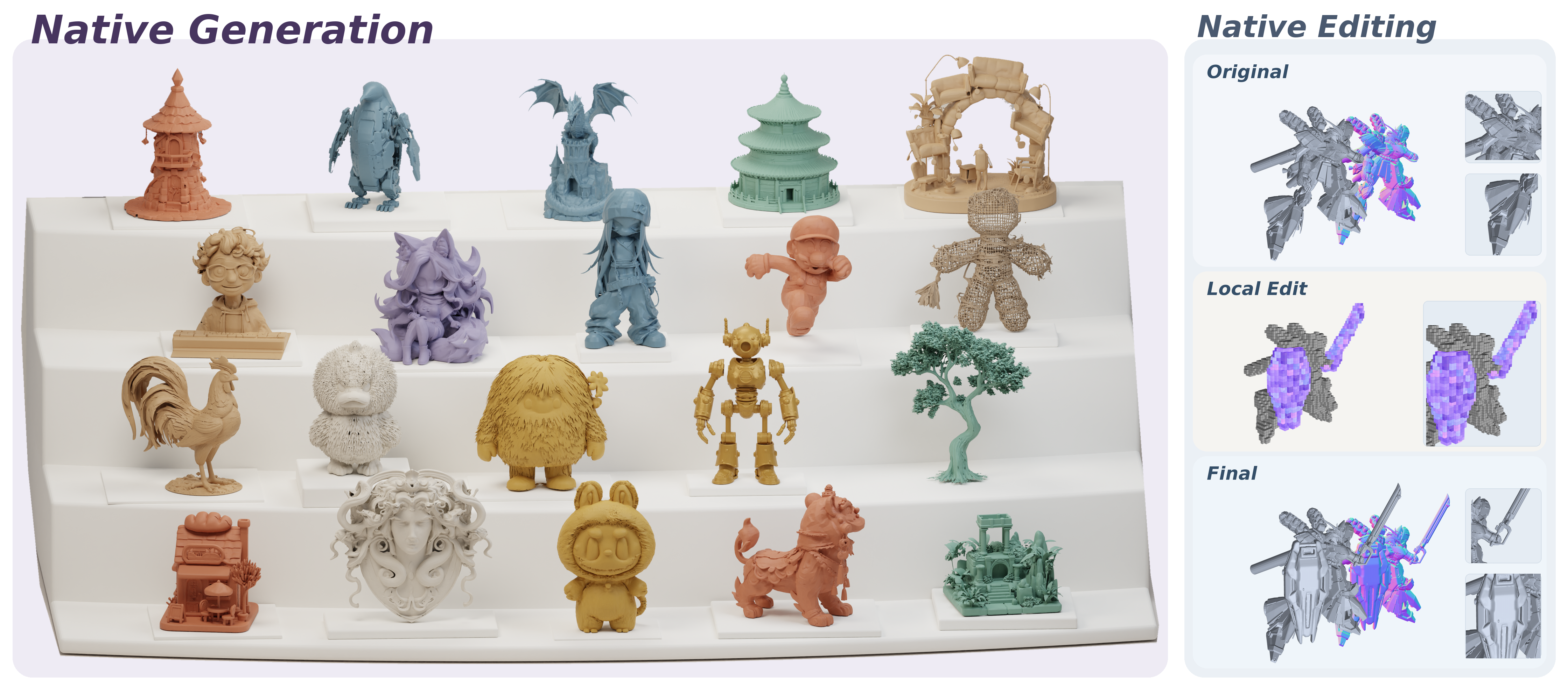}
\figcap{1}{GRAVER generates high-fidelity 3D geometry directly in a structured voxel representation.}
\end{minipage}
\clearpage
\section{Introduction}
3D assets underpin applications in gaming, film, AR/VR, robotics, and industrial design, yet their creation and modification remain labor-intensive. A practical image-to-3D system should therefore support not only geometric synthesis but also subsequent manipulation: users need to inspect local structure, modify selected regions, and retain geometry that should remain unchanged. These requirements motivate a common question: can a generative model operate on a representation that is both geometrically expressive and directly editable in 3D?

Recent image-to-3D methods have made substantial progress through multiview generation and reconstruction~\citep{Liu23,Shi23,Liu24,Hong24}, learned 3D latent representations~\citep{Zhang23,Zhao23,Lan24,Wu24,Ren24,Xiang24}, and joint modeling of geometry and appearance~\citep{Xiang25,Zhang24b,Team25}. These representations make high-dimensional generation tractable, but they introduce a separation between the variables being generated and the geometry ultimately manipulated. For latent-based pipelines, fine geometry must be recovered through a learned decoder; for view-based pipelines, it must be reconciled across projections. This raises two related challenges: preserving local detail through reconstruction and expressing spatially localized edits in the model's generative representation.

Generating directly in raw geometric space offers a complementary approach. When the generated variables are spatially indexed geometric quantities, supervision can act directly on the final field, and edits can be specified at explicit 3D locations. However, this alignment comes at a substantial computational cost: dense volumetric storage grows cubically with resolution, although the surface occupies only a small fraction of the domain. The representation must also accommodate geometry for which a consistent inside--outside assignment is inconvenient, including open and non-watertight surfaces. Unsigned distance fields (UDFs) provide a suitable geometric description without requiring such an assignment~\citep{Long22,Guillard21}. The challenge is thus to retain direct access to fine geometry without paying the cost of dense high-resolution generation.

We introduce GRAVER, an image-conditioned framework that combines compact structural generation with raw-space geometric synthesis. Its central design separates where to generate from what geometry to generate. A coarse stage establishes active blocks, a support stage generates sparse latents and decodes them into local surface support, and a final stage directly models fine block-wise UDF values through support-conditioned flow matching. Crucially, learned compression is used for the coarse layout and surface support, while fine distance values remain the generative state of the final stage rather than the output of a geometry autoencoder. A clean-state prediction objective supervises these values directly, and support-restricted dynamics keep unsupported regions at a deterministic far-field value. The resulting field is converted into a mesh by sparse marching cubes.

The same representation also provides an interface for native 3D editing. Because block coordinates, support masks, and distance values have explicit spatial meaning, users can modify support, compose geometric regions, and retain selected UDF blocks while synthesizing edited content. Editing therefore acts on the geometric representation used for generation, rather than requiring an edit to be expressed solely through image projections or latent variables. This connection between synthesis and manipulation is central to our approach: explicit geometry is not merely the final output, but also the space in which fine generation and spatial control are defined.

\textbf{Contributions.}
\begin{enumerate}
\item \textbf{Raw-space fine geometry generation.} We introduce a support-conditioned flow model that directly generates explicit UDF values, placing fine geometric supervision in the generated field rather than behind a learned geometry decoder.
\item \textbf{Native 3D editing.} We expose a spatially addressable representation for support manipulation, geometric composition, and selective UDF preservation, connecting image-conditioned synthesis with explicit control over editable regions.
\item \textbf{Hierarchical support--geometry factorization.} We combine compact latent support generation with explicit block-UDF refinement, concentrating high-resolution prediction on active blocks and restricting stochastic field evolution to their near-surface support.
\end{enumerate}

\clearpage
\fontsize{10.05}{11.35}\selectfont\displaygaps
\section{Related Work}
\subsection{Image-conditioned 3D generation}
Image-conditioned 3D generation mainly follows three paradigms. View-mediated methods lift 2D priors through multiview synthesis or score distillation~\citep{Liu23,Shi23,Liu24,Poole22,Lin23,Wang23b}; feed-forward reconstruction models regress triplanes or related intermediates from a single image~\citep{Hong24,Wang23a,Tochilkin24,Tang24,Xu24,Huang25}; and latent-native methods generate in learned 3D latent spaces~\citep{Zhao23,Lan24,Wu24,Wu25,Ren24,Xiang24}. Recent asset-level systems extend the latent-native line toward joint geometry-and-material generation~\citep{Xiang25,Zhang24b,Team25,Chen25c,Li25a,Li25b,Chen25b}. Across these families, scalability usually comes from view space, triplane-style intermediates, or learned 3D latents rather than from direct geometry generation.

This design improves practicality but weakens geometric supervision: view-based methods optimize image consistency, reconstruction models are constrained by the chosen intermediate, and latent-native methods inherit tokenizer or compression error. GRAVER instead factorizes generation along a geometric hierarchy---block coordinates, occupancy support, and local UDF detail. Its latent stages are tied to explicit structural targets, while the final stage operates directly on geometric values.

\subsection{Explicit geometry and sparse structure}
Explicit 3D generation spans sparse voxel hierarchies, mesh-centric models, and local surface or field representations. Prior work shows that hierarchical sparsity helps scale geometry generation, while mesh or remeshed-surface methods improve explicitness and surface quality from different directions~\citep{Ren24,Nash20,Siddiqui23,Chen24b,Weng25,Chen24a,Lin25,Shen21,Shen23,Lyu24,Gu24,Kerbl23,Zhang24a,Yang25,Yariv24,Yu24}. SparseFlex and Sparc3D are especially close in spirit because they emphasize high-resolution geometry and highlight the limitations of watertight conversion or latent bottlenecks~\citep{He25,Li25c}.

Our position is narrower: sparsity is not only an efficiency tool but also the supervision decomposition itself. GRAVER first predicts sparse support and then generates local blockwise UDFs, placing the high-resolution generative state in explicit geometric variables rather than in latent voxels or mesh-token sequences.

\subsection{Implicit fields, topology, and direct diffusion in 3D}
Occupancy Networks and DeepSDF established continuous fields as an alternative to dense voxels, and later work such as NeuS and VolSDF improved geometry-aware reconstruction~\citep{Mescheder18,Park19,Wang21,Yariv21}. However, occupancy and signed distance fields still favor watertight surfaces. UDF-based methods instead show that unsigned distance better accommodates open surfaces and arbitrary topology~\citep{Long22,Guillard21}.

For generation, many diffusion methods still move to auxiliary domains such as point clouds, SDF-oriented spaces, or wavelet representations~\citep{Nichol22,Cheng23,Chou22,Zhou24}. Motivated by recent direct-generation results in native data spaces~\citep{Hoogeboom23,Hoogeboom24,Chen25a,Yu25,LiHe25,Lu26}, GRAVER keeps the representation geometry-first and predicts local UDF values directly after sparse structure has been determined.

\section{Method}
\subsection{Overview}
As illustrated in Figure~\ref{fig2}, GRAVER is an image-conditioned 3D generator that separates global localization, surface support, and fine geometry. Stage 1 generates active blocks on a global $G^3$ grid. Stage 2 generates sparse support latents and decodes them into an $S^3$ support mask within each active block. Stage 3 directly generates fine unsigned distance values on a local $D^3$ lattice, conditioned on the decoded support. The final mesh is extracted using sparse marching cubes~\citep{Lorensen87}. The key idea is to model surface support in a compact latent space while retaining explicit distance values for fine geometric synthesis.
\papertext
\clearpage

\begin{minipage}{\linewidth}
\centering
\makebox[\linewidth]{\includegraphics[width=1.055\linewidth]{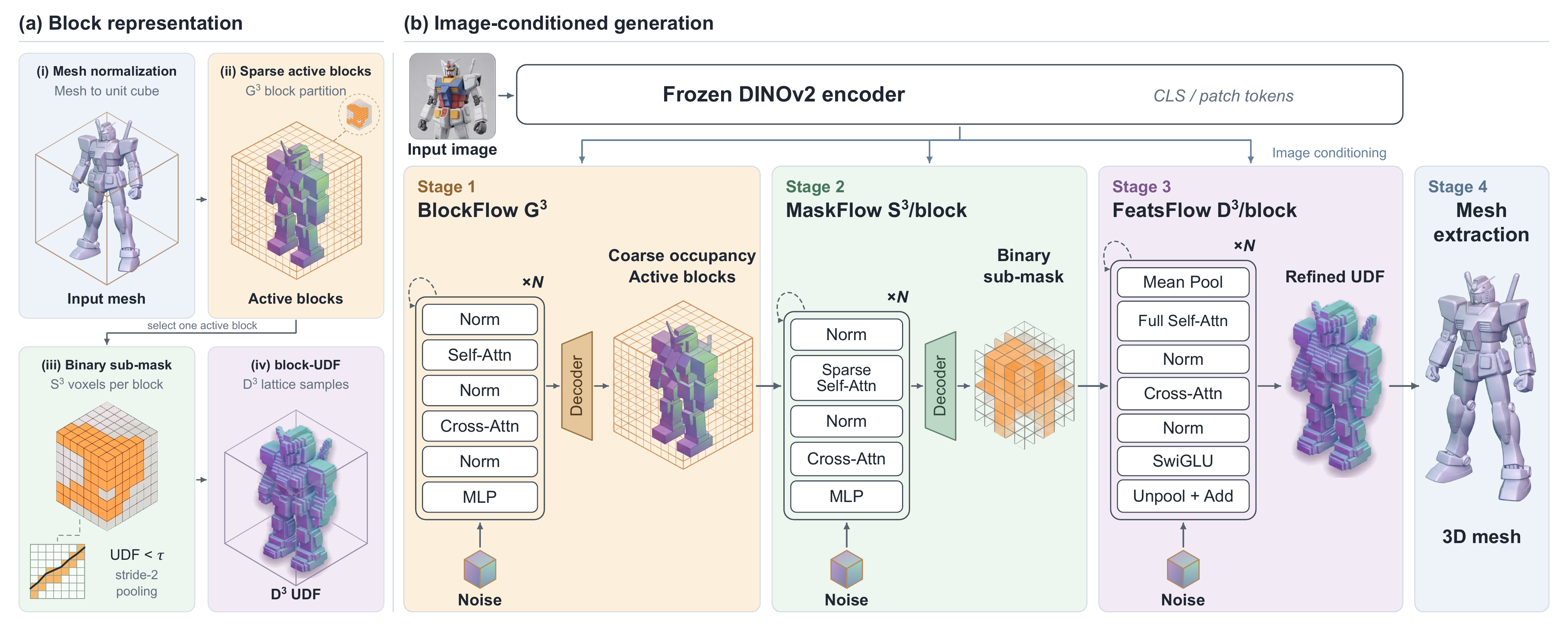}}
\figcap{2}{Overview of GRAVER and Block-UDF representation. \textbf{(a)} A mesh is decomposed into sparse blocks, each represented by a local $D^3$ UDF and an $S^3$ binary support mask. \textbf{(b)} Given an image, DINOv2 image tokens condition three stages that progressively predict the active-block layout, support masks, and fine UDF values. Sparse marching cubes then reconstructs the final 3D mesh.}
\end{minipage}

\subsection{Block-UDF Representation}
We normalize each mesh into a canonical cube and partition the domain into $G^3$ blocks. Each active block $b$ stores a local unsigned distance field (UDF) $\mathbf{u}_b\in[0,1]^{D^3}$. Adjacent blocks share boundary samples, giving an effective global resolution of $R=G(D-1)$. For a surface $\mathcal{M}$, normalized distances are defined as
\begin{equation}
 u(\mathbf{x})=\min\left(\frac{d(\mathbf{x},\mathcal{M})}{\tau},1\right),\qquad
 \tau=\frac{\kappa}{R},
\end{equation}
where $\kappa$ controls the truncation width in grid intervals and 1 denotes the far field. We retain a sparse set of surface-relevant blocks $\B$ and summarize each local field with a binary support mask $\mathbf{m}_b\in\{0,1\}^{S^3}$:
\begin{equation}
 m_{b,c}=\mathbf{1}\!\left[\min_{j\in\mathcal V_c}u_{b,j}<\tau_{\rm sup}\right],
\end{equation}
where $\mathcal V_c$ contains the fine samples assigned to subcell $c$. This representation provides three nested targets: block coordinates, surface support, and fine distances. We use $G=64$, $S=8$, and $D=16$, yielding a $512^3$ support grid and an effective UDF resolution of $R=960$.

\subsection{Progressive Geometry Generation}
\textbf{Stage 1: Global Block Layout.}\enspace Following the sparse-structure VAE design of TRELLIS 2~\citep{Xiang25}, Stage 1 models the global block layout in a compact latent space. An image-conditioned flow model generates a dense $16^3$ latent with eight channels, which a frozen sparse-structure decoder maps to occupancy on the $G^3$ block grid. Thresholding the decoded occupancy yields the active block set $\mathcal{B}$ that indexes the subsequent stages. This stage establishes the coarse spatial structure, leaving surface support and fine distances to the following stages.

\textbf{Stage 2: Latent Surface Support.}\enspace Stage 2 models the distribution of local surface-support masks in a learned sparse latent space. A sparse occupancy VAE encodes the fine binary support into compact latent features. The encoder compresses the fine support through three spatial downsampling stages, producing a Gaussian posterior with a 32-dimensional latent at each retained coarse coordinate. The decoder reverses this hierarchy through learned subdivision: at each level, a parent feature predicts eight child-occupancy logits, and sparse upsampling instantiates the selected children. Three subdivision levels recover the support on the $512^3$ grid.

\clearpage
\setlength{\abovedisplayskip}{8pt}\setlength{\belowdisplayskip}{8pt}
\setlength{\abovedisplayshortskip}{6pt}\setlength{\belowdisplayshortskip}{6pt}
The VAE is trained with
\begin{equation}
 \Lcal_{\rm VAE}=\lambda_{\rm sub}\Lcal_{\rm sub}+\lambda_{\rm rec}\Lcal_{\rm rec}+\lambda_{\rm KL}\Lcal_{\rm KL},
\end{equation}
where $\Lcal_{\rm sub}$ supervises child occupancy at each level, $\Lcal_{\rm rec}$ supervises occupancy logits on the ground-truth support, and $\Lcal_{\rm KL}$ regularizes the posterior toward a standard Gaussian. Training uses ground-truth subdivision, whereas inference uses predicted subdivision.

After VAE training, we freeze the autoencoder and use channel-wise normalized posterior means as flow-matching targets. Let $\mathbf z_0$ denote these sparse latents. Following flow matching~\citep{Lipman23}, we construct
\begin{equation}
 \mathbf z_s=(1-s)\mathbf z_0+\big[\sigma_{\min}+(1-\sigma_{\min})s\big]\,\bm{\eps},
 \qquad \bm{\eps}\sim\mathcal{N}(\mathbf 0,\mathbf I),
\end{equation}
where $s=1$ corresponds to noise. A sparse transformer predicts the corresponding velocity:
\begin{equation}
 \Lcal_{\rm lat}=\mathbb{E}_{s,\bm{\eps}}\left[\left\|v_\theta(\mathbf z_s,s,\mathbf c;\B)
 -\big((1-\sigma_{\min})\bm{\eps}-\mathbf z_0\big)\right\|_2^2\right].
\end{equation}
Here $\mathbf c$ denotes DINOv2 image tokens~\citep{Oquab24}. The transformer uses sparse self-attention with rotary positional encoding and cross-attention to $\mathbf c$. At inference, sampled latents are denormalized and decoded into binary support masks $\hat{\mathbf m}_b$.

\textbf{Stage 3: Support-Conditioned Fine UDF.}\enspace Stage 3 predicts explicit UDF values without a separate geometry decoder. Each block uses one token with a 64-dimensional bottleneck between its $D^3$ input and output fields. Pooled sparse attention in early layers aggregates coarse context, followed by windowed attention for local refinement.

The support serves two distinct purposes. A max-pooled $4^3$ mask provides a compact conditioning signal, while the native $8^3$ mask is upsampled to $D^3$ and dilated to define a binary gate $\mathbf q$. The gate restricts the stochastic field to a neighborhood of the support. Using $t=0$ for noise and $t=1$ for data, the corrupted field is
\begin{equation}
 \mathbf x_t=\mathbf q\odot\big[t\mathbf u+(1-t)\bm{\eps}_u\big]+(1-\mathbf q)\odot\ones,
 \qquad \bm{\eps}_u\sim\mathcal N(\mathbf 0,\sigma_u^2\mathbf I).
\end{equation}
Thus, unsupported samples remain at the deterministic far-field value throughout generation.

The network predicts the clean UDF $\hat{\mathbf u}$. We use a velocity-weighted squared residual,
\begin{equation}
 e_{b,j}=q_{b,j}\left(\frac{\hat u_{b,j}-u_{b,j}}{\max(1-t,0.05)}\right)^2,
\end{equation}
and aggregate it over a narrow marching-cubes band, a wider near-surface band, and the remaining far field:
\begin{equation}
 \Lcal_{\rm udf}^{(b)}=\lambda_{\rm mc}\bar e_{\Omega_{\rm mc}}+\lambda_{\rm near}\bar e_{\Omega_{\rm near}}+\lambda_{\rm far}\bar e_{\Omega_{\rm far}}.
\end{equation}
Here $\bar e_\Omega$ denotes the mean residual over the corresponding distance band, with zero contribution from gated-out samples. The per-block objective is reweighted by a neighborhood-complexity factor and averaged per sample. An additional gradient-based regularizer supervises local field orientation.

\textbf{Sampling and Mesh Extraction.}\enspace Generation proceeds stage-wise. Stage 2 integrates the latent velocity field from $s=1$ to $s=0$ with Euler steps, followed by support decoding. Stage 3 integrates the clean-field prediction from $t=0$ to $t=1$:
\begin{equation}
 \begin{aligned}
 \tilde{\mathbf x}_{t+\Delta t}&=\mathbf x_t+\Delta t\frac{\hat{\mathbf u}_\theta(\mathbf x_t,t,\mathbf c,\mathbf m)-\mathbf x_t}{\max(1-t,0.05)},\\
 \mathbf x_{t+\Delta t}&=\mathbf q\odot\tilde{\mathbf x}_{t+\Delta t}+(1-\mathbf q)\odot\ones .
 \end{aligned}
\end{equation}
We use Heun correction for UDF sampling and take the clean prediction at the final step. Classifier-free guidance is applied to the image-conditioned predictions. Before meshing, predictions at shared block vertices are averaged. Sparse marching cubes extracts the positive UDF isosurface at $1/\kappa$, followed by mesh cleanup and normal-aware smoothing.

\clearpage
\fontsize{10}{11.3}\selectfont\displaygaps\setlength{\parskip}{2.5pt}
\subsection{Native Local 3D Editing}
We perform local editing through support recomposition followed by selective UDF replacement. The block layout $\B$ remains fixed, while a binary mask $\mathbf r$ selects editable support cells. Conditioned on the edited image, Stage 2 samples and decodes a support proposal $\hat{\mathbf m}$. We preserve the original support elsewhere:
\begin{equation}
 \mathbf m'=\mathbf r\odot\hat{\mathbf m}+(1-\mathbf r)\odot\mathbf m.
\end{equation}
The selected region may include previously unsupported cells, allowing support to be added as well as removed. Stage 3 then samples a gate-clamped UDF proposal $\tilde{\mathbf u}$ conditioned on the edited image and $\mathbf m'$. Both the compact mask conditioning and the fine-grid gate are recomputed from $\mathbf m'$. Let $\mathbf r^\uparrow$ denote the corresponding fine-grid edit footprint, including gate dilation. After averaging shared block vertices, we compose
\begin{equation}
 \mathbf u'=\mathbf r^\uparrow\odot\tilde{\mathbf u}+(1-\mathbf r^\uparrow)\odot\mathbf u.
\end{equation}
The proposal is retained only inside the editable footprint; all other UDF samples are copied exactly from the original field. Preservation is thus a hard constraint rather than a consistency objective. Support insertion, deletion, and replacement enable the corresponding edits within $\mathcal{B}$. This field-level guarantee applies before mesh cleanup and smoothing.

\section{Experiments}
We study three goals: (i) comparison with representative image-conditioned 3D generators, (ii) validation of the Stage 3 sparse design, and (iii) evaluation of native editing, together with preliminary appearance reuse. We refer to the stages as Stage 1 (block layout), Stage 2 (support mask), and Stage 3 (fine UDF).

\subsection{Experimental Setup}
Unless otherwise stated, all methods are evaluated under a shared image-conditioned protocol, and generated shapes are converted to meshes before geometry evaluation. We report an end-to-end comparison with representative baselines, controlled ablations of the Stage 3 fine-UDF predictor, and native-editing experiments. Implementation and training details are provided in the supplementary material.

\subsection{Baselines}
Our external comparison set covers representative image-to-3D systems that generate geometry through latent or implicit intermediate spaces, including TRELLIS, TRELLIS 2, Hunyuan3D 2.1, and UltraShape. These methods are the most relevant reference points because they target the same single-image 3D generation problem but do not predict an explicit sparse UDF hierarchy. Table~\ref{tab1} reports the resulting quantitative comparison under a shared evaluation protocol.

Beyond external baselines, we compare against internal variants of GRAVER. These include simplified pipelines that remove the explicit Stage 2 support-mask transfer used to gate Stage 3 supervision, as well as alternative Stage 3 training parameterizations such as v-prediction versus x-prediction. These controlled comparisons help separate the benefits of the explicit sparse hierarchy from the benefits of the optimization objective.

\subsection{Quantitative Comparison}
Our full end-to-end benchmark evaluates image--shape semantic alignment and perceptual quality under a shared protocol.

\begin{minipage}{\linewidth}
\tabcap{1}{Quantitative comparison on image-conditioned 3D generation (higher is better). CLIP-N, ULIP-2~\citep{Xue24}, and Uni3D~\citep{Zhou23} evaluate semantic alignment and are reported as mean $\pm$ standard deviation; Quality-LLM is the mean LLM rating.}
\centering
\fontsize{9.25}{11.7}\selectfont
\setlength{\tabcolsep}{2pt}
\renewcommand{\arraystretch}{1.21}
\begin{tabular*}{\linewidth}{@{\extracolsep{\fill}}lcccc@{}}
\toprule
\textbf{Method} & \textbf{CLIP-N} $\uparrow$ & \textbf{ULIP-2} $\uparrow$ & \textbf{Uni3D} $\uparrow$ & \textbf{Quality-LLM} $\uparrow$ \\
\midrule
TRELLIS & 0.6730\,$\pm$\,0.0690 & \textbf{0.3556\,$\pm$\,0.0966} & 0.3495\,$\pm$\,0.0860 & 6.73 \\
Hunyuan3D 2.1 & 0.6661\,$\pm$\,0.0709 & 0.3333\,$\pm$\,0.0982 & 0.3382\,$\pm$\,0.0759 & 7.30 \\
UltraShape & 0.6716\,$\pm$\,0.0682 & 0.3400\,$\pm$\,0.1000 & 0.3414\,$\pm$\,0.0797 & 7.32 \\
TRELLIS 2 & \textbf{0.6867\,$\pm$\,0.0633} & 0.3493\,$\pm$\,0.0901 & \underline{0.3538\,$\pm$\,0.0743} & \textbf{7.85} \\
\midrule
\textbf{GRAVER (Ours)} & \underline{0.6826\,$\pm$\,0.0607} & \underline{0.3497\,$\pm$\,0.0813} & \textbf{0.3568\,$\pm$\,0.0668} & \underline{7.45} \\
\bottomrule
\end{tabular*}
\end{minipage}

\clearpage
\papertext\setlength{\parskip}{4pt}
Table~\ref{tab1} shows that TRELLIS 2 leads CLIP-N and Quality-LLM, TRELLIS leads ULIP-2, and GRAVER leads Uni3D. GRAVER ranks second on the other three metrics, demonstrating balanced performance. For the three embedding metrics, the gaps among leading methods are small relative to the reported standard deviations, so the ranking varies with the evaluation encoder and across samples. This supports using multiple complementary metrics rather than a single embedding space.

\begin{minipage}{\linewidth}
\centering
\makebox[\linewidth]{\includegraphics[width=1.05\linewidth]{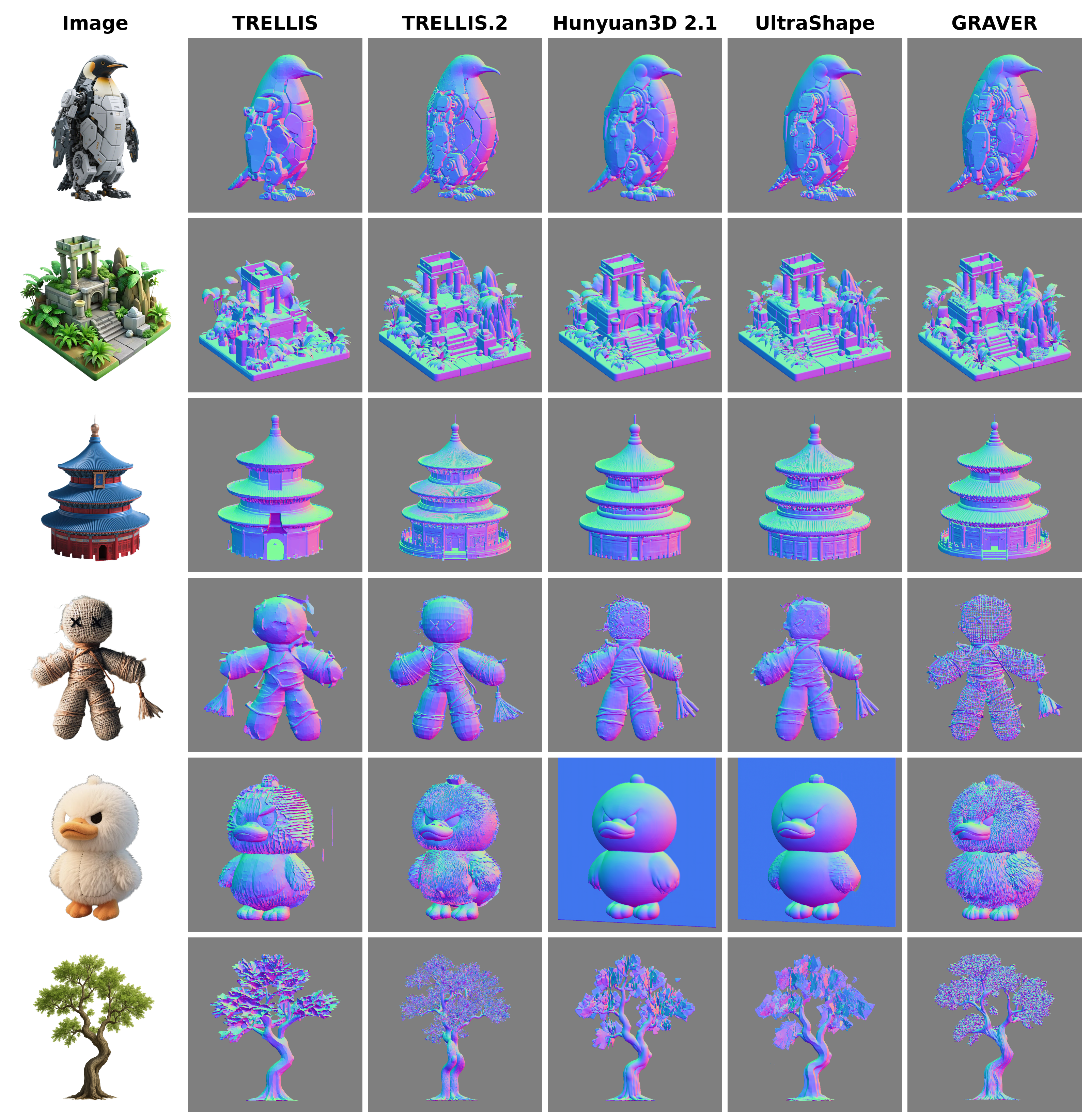}}
\figcap{3}{Qualitative comparison against baseline image-to-3D methods.}
\end{minipage}

Figure~\ref{fig3} provides the qualitative baseline comparison used in our experiment section. It focuses on failure modes that are especially informative for explicit sparse generation: thin structures, disconnected components, block-boundary continuity, and high-curvature surface regions. These cases are where the coarse-to-fine decomposition is most likely to matter, because Stage 1 determines global support, Stage 2 determines where local geometry is allowed to exist, and Stage 3 determines the final surface detail.

\clearpage
\fontsize{10.8}{13.5}\selectfont\displaygaps
\subsection{Ablation Study}
All ablations in this subsection are performed on the Stage 3 fine-UDF predictor (the ``fine-feats'' module in the implementation), since this final prediction stage is where most of the surface-quality gains are decided. Unless otherwise stated, we report a single metric, $\mathrm{MSE}_{\mathrm{mc}}$, which we use as a training-surface-accuracy loss. Concretely, after extracting the predicted surface and the ground-truth surface in the marching-cubes band, we measure the mean squared distance from predicted surface samples to their nearest ground-truth surface samples; lower is better. Intuitively, a lower $\mathrm{MSE}_{\mathrm{mc}}$ means that the reconstructed surface lies closer to the target geometry in the region that most directly determines the final mesh quality. We group the study into four parts: prediction/loss parameterization, time shift, mask resolution, and bottleneck dimension, summarized in Table~\ref{tab2}.

\begin{minipage}{\linewidth}
\vspace{12pt}\tabcap{2}{Stage 3 ablations ($\MSE\downarrow$).}
\fontsize{10.15}{13.5}\selectfont\vspace{4pt}
\setlength{\tabcolsep}{2.5pt}
\renewcommand{\arraystretch}{1.42}
\begin{minipage}[t]{.589\linewidth}
\centering
\textbf{(a) Prediction / Loss}\par\vspace{3pt}
\begin{tabular*}{\linewidth}{@{\extracolsep{\fill}}lccc@{}}
\toprule
&$x$-Prediction&$v$-Prediction&$\eps$-Prediction\\
\midrule
$x$-loss&$4.3\times10^{-4}$&0.957&2.112\\
$v$-loss&$\bm{2.7\times10^{-4}}$&\textbf{0.859}&\textbf{2.074}\\
$\eps$-loss&$3.7\times10^{-4}$&1.129&2.198\\
\bottomrule
\end{tabular*}
\end{minipage}\hfill
\begin{minipage}[t]{.365\linewidth}
\centering
\textbf{(c) Mask Prediction}\par\vspace{3pt}
\begin{tabular*}{\linewidth}{@{\extracolsep{\fill}}lc@{}}
\toprule
Setting&$\MSE$\\
\midrule
no mask&$8.3\times10^{-4}$\\
mask $(D/2)^3$&$\bm{2.2\times10^{-4}}$\\
mask $(D/4)^3$&$2.7\times10^{-4}$\\
mask $(D/8)^3$&$3.9\times10^{-4}$\\
\bottomrule
\end{tabular*}
\end{minipage}
\par\vspace{15pt}
\begin{minipage}[t]{.589\linewidth}
\centering
\textbf{(b) Time Shift}\par\vspace{3pt}
\begin{tabular*}{\linewidth}{@{\extracolsep{\fill}}lccc@{}}
\toprule
$\mu$&$x$-Prediction&$v$-Prediction&$\eps$-Prediction\\
\midrule
$\phantom{-}0.0$&$14.0\times10^{-4}$&1.21&4.68\\
$-0.4$&$9.7\times10^{-4}$&1.09&4.18\\
$-0.8$&$\bm{3.2\times10^{-4}}$&\textbf{0.96}&\textbf{3.72}\\
$-1.2$&$5.3\times10^{-4}$&1.03&3.89\\
\bottomrule
\end{tabular*}
\end{minipage}\hfill
\begin{minipage}[t]{.365\linewidth}
\centering
\textbf{(d) Bottleneck Dimension}\par\vspace{3pt}
\begin{tabular*}{\linewidth}{@{\extracolsep{\fill}}lc@{}}
\toprule
Dimension&$\MSE$\\
\midrule
none&$12.1\times10^{-4}$\\
256&$2.9\times10^{-4}$\\
128&$2.6\times10^{-4}$\\
64&$\bm{2.5\times10^{-4}}$\\
\bottomrule
\end{tabular*}
\end{minipage}
\end{minipage}

\vspace{11pt}
The prediction/loss ablation supports the final clean-state parameterization: x-prediction with the velocity-weighted loss achieves the lowest error. The time-shift sweep consistently favors a moderately negative shift, with $\mu=-0.8$ performing best for all three prediction targets. The masking ablation is particularly important: transferring the Stage 2 support mask sharply reduces near-surface error, and the native $(D/2)^3=8^3$ setting gives the best result among the tested resolutions.

The bottleneck study suggests that lightweight compression is not only a memory-saving device but also an effective regularizer for the transformer backbone. All tested bottlenecks improve over the uncompressed input, with dimension 64 giving the lowest error. Together with the external comparison, these ablations connect the end-to-end results to the support transfer, objective, time shift, and bottleneck used by the final model.

\clearpage
\subsection{Native Editing}
Beyond generation, GRAVER's explicit block-UDF representation supports 3D inpainting and local editing by regenerating selected spatial regions while retaining support masks and UDF values elsewhere.

\textbf{Local editing.}\enspace We partition the sparse field into editable and fixed regions, regenerate only the editable region, and preserve the original field elsewhere. Figure~\ref{fig5}A repairs defects around the throat and clothing by regenerating their support and fine UDF values. Figures~\ref{fig5}B--C show larger add, remove, and replace operations. In each case, editing is performed in the native spatial representation, so satisfactory regions can be retained rather than regenerated with the entire asset.

\textbf{Local preservation.}\enspace Local editing is useful only if the unedited region remains stable. We therefore fix vertical regions covering 0\%, 20\%, 50\%, or 100\% of the asset height and regenerate the remainder. Table~\ref{tab3} reports differences over both the full asset and the fixed region for model-generated and artist-authored inputs. Preserving both the support mask and fine UDF values improves most fixed-region geometry and rendered-normal metrics over preserving the mask alone; the main exception is surface drift on artist-authored assets, where remeshing and smoothing can move the extracted surface despite field-level preservation. Larger fixed regions also generally increase full-asset similarity. Figure~\ref{fig4} visualizes the corresponding rendered differences.

\begin{minipage}{\linewidth}
\centering
\includegraphics[width=\linewidth]{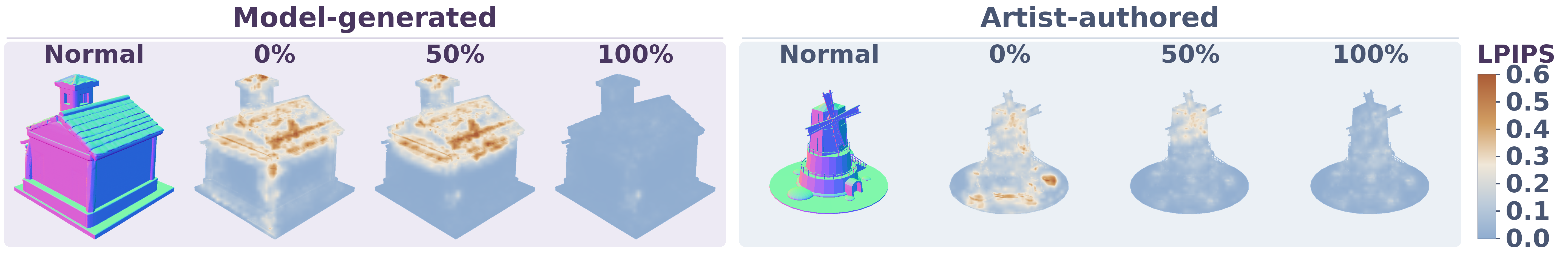}
\figcap{4}{LPIPS differences in regeneration under different fixed-region ratios.}
\end{minipage}

\textbf{Small-scale PBR texturing.}\enspace We also adapt Stage 3 to predict blockwise PBR attributes while keeping the Stage 1 layout and Stage 2 mask fixed. The supplementary material describes this preliminary appearance-prediction experiment; it is not part of the geometry benchmark above.

\begin{minipage}{\linewidth}
\centering
\makebox[\linewidth]{\includegraphics[width=1.05\linewidth]{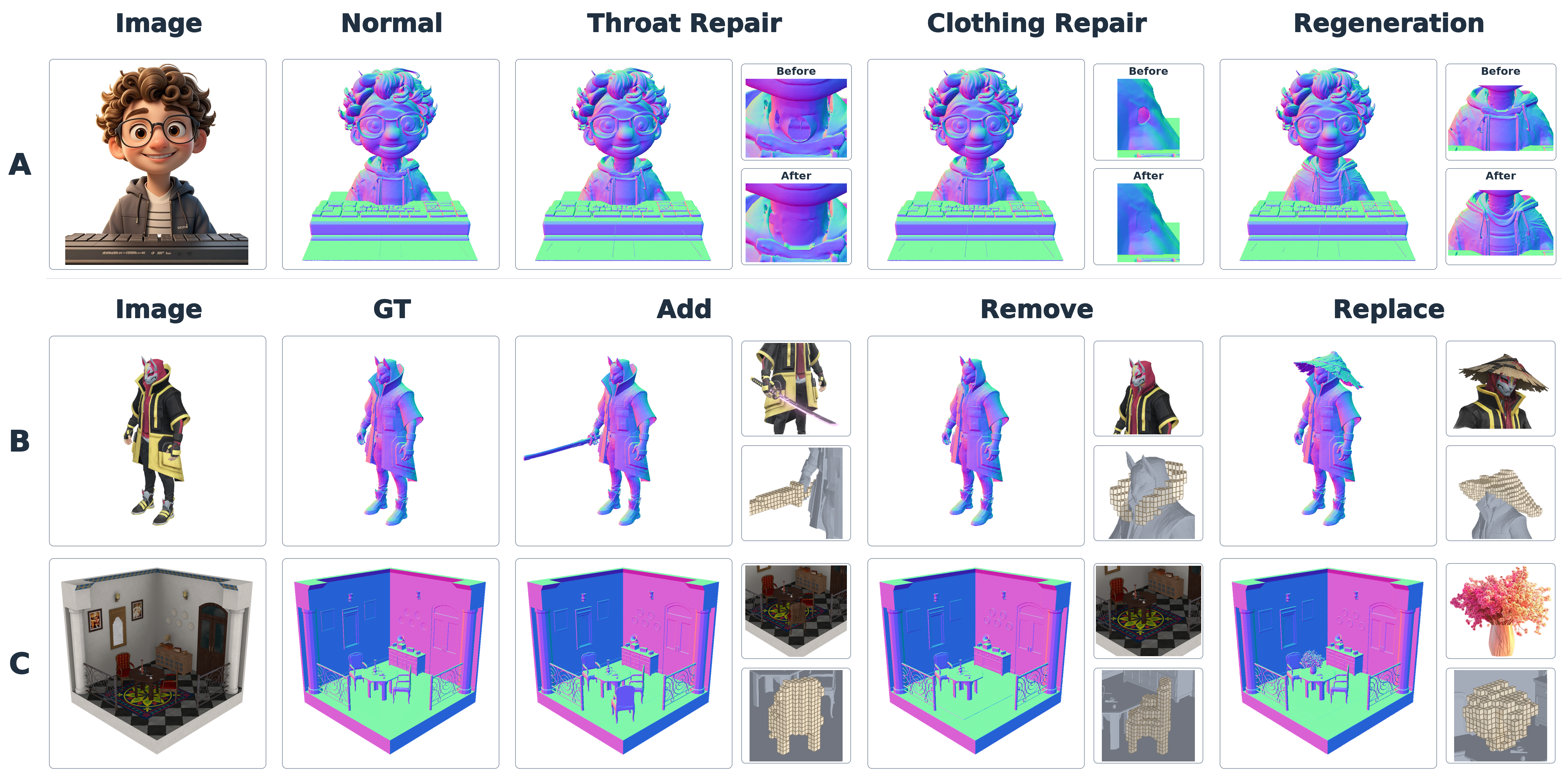}}
\figcap{5}{Native edits on 3D assets while retaining unedited geometry.}
\end{minipage}

\clearpage
\papertext
\newcommand{\metricpanel}[2]{%
{\centering\textbf{#1}\par}\vspace{2pt}
\begin{tabular*}{\linewidth}{@{\extracolsep{\fill}}llrrrrrr@{}}
\toprule
&&\multicolumn{3}{c}{Geometry}&\multicolumn{3}{c}{Normal images}\\
\cmidrule(lr){3-5}\cmidrule(l){6-8}
Setting&Method&$\mathrm{NC}_{\rm abs}$ (\%) $\uparrow$&F-score (\%) $\uparrow$&Drift ($h$) $\downarrow$&LPIPS $\downarrow$&SSIM $\uparrow$&CLIP-N $\uparrow$\\
\midrule
#2
\bottomrule
\end{tabular*}}
\begin{minipage}{\linewidth}
\tabcap{3}{Quantitative fixed-region preservation during native editing.}
\centering
\fontsize{9.1}{10.2}\selectfont\setlength{\tabcolsep}{2pt}\renewcommand{\arraystretch}{1.01}
\metricpanel{Model-generated}{%
\multicolumn{8}{@{}l}{\itshape (a) All: full region} \\[-0.6pt]
\multirow{2}{*}{Fix@0} & Mask only & 87.991 & 59.294 & 1.4443 & 0.1750 & 0.5907 & 0.9774 \\
 & Mask + Feats & 87.996 & 59.315 & 1.4438 & 0.1751 & 0.5907 & 0.9778 \\
\addlinespace[1.7pt]
\multirow{2}{*}{Fix@20} & Mask only & 89.269 & 65.251 & 1.2462 & 0.1596 & 0.6368 & 0.9793 \\
 & Mask + Feats & 89.586 & 66.108 & 1.2013 & 0.1578 & 0.6470 & 0.9797 \\
\addlinespace[1.7pt]
\multirow{2}{*}{Fix@50} & Mask only & 93.086 & 79.327 & 0.7762 & 0.1174 & 0.7275 & 0.9833 \\
 & Mask + Feats & 94.163 & 81.681 & 0.6545 & 0.1093 & 0.7559 & 0.9837 \\
\addlinespace[1.7pt]
\multirow{2}{*}{Fix@100} & Mask only & 97.772 & 96.537 & 0.2111 & 0.0260 & 0.8976 & 0.9967 \\
 & Mask + Feats & \textbf{99.525} & \textbf{99.998} & \textbf{0.0172} & \textbf{0.0057} & \textbf{0.9544} & \textbf{0.9994} \\
\midrule
\multicolumn{8}{@{}l}{\itshape (b) Fix: fixed region} \\[-0.6pt]
\multirow{2}{*}{Fix@20} & Mask only & 97.427 & 96.289 & 0.2219 & 0.0244 & 0.8572 & 0.9868 \\
 & Mask + Feats & 99.319 & 99.951 & 0.0216 & 0.0124 & 0.9238 & 0.9919 \\
\addlinespace[1.7pt]
\multirow{2}{*}{Fix@50} & Mask only & 97.709 & 96.285 & 0.2208 & 0.0271 & 0.8831 & 0.9907 \\
 & Mask + Feats & 99.492 & 99.985 & 0.0173 & 0.0091 & 0.9447 & 0.9958 \\
\addlinespace[1.7pt]
\multirow{2}{*}{Fix@100} & Mask only & 97.772 & 96.537 & 0.2111 & 0.0260 & 0.8976 & 0.9967 \\
 & Mask + Feats & \textbf{99.525} & \textbf{99.998} & \textbf{0.0172} & \textbf{0.0057} & \textbf{0.9544} & \textbf{0.9994} \\%
}
\par\vspace{8pt}
\metricpanel{Artist-authored}{%
\multicolumn{8}{@{}l}{\itshape (a) All: full region} \\[-0.6pt]
\multirow{2}{*}{Fix@0} & Mask only & 91.026 & 46.257 & 1.5795 & 0.2004 & 0.5509 & 0.9701 \\
 & Mask + Feats & 91.027 & 46.284 & 1.5791 & 0.2006 & 0.5509 & 0.9703 \\
\addlinespace[1.7pt]
\multirow{2}{*}{Fix@20} & Mask only & 92.755 & 57.008 & 1.2508 & 0.1761 & 0.6028 & 0.9726 \\
 & Mask + Feats & 92.960 & 65.026 & 1.2822 & 0.1740 & 0.6127 & 0.9729 \\
\addlinespace[1.7pt]
\multirow{2}{*}{Fix@50} & Mask only & 94.640 & 63.068 & 1.0975 & 0.1340 & 0.6742 & 0.9768 \\
 & Mask + Feats & 95.137 & 75.852 & 1.1460 & 0.1269 & 0.6983 & 0.9774 \\
\addlinespace[1.7pt]
\multirow{2}{*}{Fix@100} & Mask only & 97.366 & 70.154 & \textbf{0.9061} & 0.0706 & 0.7856 & 0.9919 \\
 & Mask + Feats & \textbf{98.524} & \textbf{88.319} & 0.9835 & \textbf{0.0524} & \textbf{0.8379} & \textbf{0.9940} \\
\midrule
\multicolumn{8}{@{}l}{\itshape (b) Fix: fixed region} \\[-0.6pt]
\multirow{2}{*}{Fix@20} & Mask only & 97.887 & 68.832 & 0.9099 & 0.0458 & 0.7844 & 0.9679 \\
 & Mask + Feats & \textbf{98.859} & \textbf{90.723} & 0.9775 & \textbf{0.0373} & 0.8283 & 0.9772 \\
\addlinespace[1.7pt]
\multirow{2}{*}{Fix@50} & Mask only & 97.712 & 69.673 & 0.9094 & 0.0606 & 0.7933 & 0.9836 \\
 & Mask + Feats & 98.660 & 89.783 & 0.9801 & 0.0487 & \textbf{0.8396} & 0.9880 \\
\addlinespace[1.7pt]
\multirow{2}{*}{Fix@100} & Mask only & 97.366 & 70.154 & \textbf{0.9061} & 0.0706 & 0.7856 & 0.9919 \\
 & Mask + Feats & 98.524 & 88.319 & 0.9835 & 0.0524 & 0.8379 & \textbf{0.9940} \\%
}
\par\vspace{4pt}
{\footnotesize $\mathrm{NC}_{\rm abs}$: normal consistency\quad F-score ($\tau=h=1/960$)\quad Drift: surface distance/$h$\quad Fix@$r$: $r$\% height fixed.\par}
\end{minipage}

\section{Conclusion}
We presented GRAVER, an image-conditioned 3D generation framework that combines latent modeling of coarse structure with direct prediction of fine UDF values in an explicit sparse space. Its block-UDF hierarchy separates active-block localization, local surface support, and fine geometry, concentrating high-resolution prediction near the surface while accommodating open and non-watertight meshes. Experiments show competitive semantic alignment, validate the support-conditioned Stage 3 design, and demonstrate that native field composition can preserve fixed regions during local editing. The framework still relies on a hand-designed hierarchy and remains computationally demanding at high resolution. Moreover, the current evaluation focuses primarily on geometry; the PBR experiment is preliminary rather than a complete appearance-generation pipeline. Future work should improve efficiency, extend the representation to larger scenes, and develop joint geometry--material generation and broader editing evaluations.

\clearpage
\section*{AI Use Statement}
Generative AI tools were used only to assist with writing and language polishing, including improvements to grammar, clarity, and presentation. They were not used to develop the core research ideas or methods, conduct experiments, analyze results, or generate scientific claims. All AI-assisted text was reviewed and revised by the authors, who take full responsibility for the final content of this work.

\begingroup
\fontsize{9.6}{11.5}\selectfont
\urlstyle{same}

\endgroup
\clearpage
\appendix
\fontsize{10}{11.45}\selectfont\displaygaps\setlength{\parskip}{3.3pt}
\section*{Supplementary Material}
\section{Network Architectures}

\begin{minipage}{\linewidth}
\tabcap{4}{Architecture summary of the three generative stages used in GRAVER.}
\centering
\setlength{\tabcolsep}{5pt}
\fontsize{8.55}{10}\selectfont\renewcommand{\arraystretch}{1.075}
\newcolumntype{Y}{>{\raggedright\arraybackslash}X}
\begin{tabularx}{\linewidth}{@{}YYY@{}}
\toprule
\textbf{Stage 1: Block-Layout Latent Flow}&\textbf{Stage 2: Mask-Latent Flow}&\textbf{Stage 3: Fine-UDF Flow}\\
\cmidrule(r){1-1}\cmidrule(lr){2-2}\cmidrule(l){3-3}
\textbf{Representation.} Dense 8-channel sparse-structure VAE latents on a $16^3$ grid
&\textbf{Representation.} 32-channel sparse occupancy-VAE latents on a $64^3$ grid
&\textbf{Representation.} Explicit UDF values on a local $D^3=16^3$ lattice\\
\addlinespace[3pt]
\textbf{VAE.} Pretrained TRELLIS 2 sparse-structure (SS) VAE encoder/decoder; the decoder maps generated latents to $64^3$ sparse block coordinates
&\textbf{VAE.} SparseTrellis2OccupancyVAE; channels [64, 128, 256, 512], latent dim. 32\par
\textbf{VAE blocks.} Sparse ConvNeXt blocks with sparse down/up ResBlocks
&\textbf{Support.} Native $8^3$ mask for gating; max-pooled $4^3$ mask for conditioning\par
\textbf{Block input.} Bottleneck dim. 64\\
\addlinespace[3pt]
\textbf{Input.} Noisy structure latents, 8 channels&
\textbf{Input.} Noisy sparse occupancy latents and their coordinates&
\textbf{Input.} Gate-clamped noisy UDF values on the active sparse block set\\
\addlinespace[3pt]
\textbf{Condition.} DINOv2 ViT-L/14-reg image features, 1024 channels&
\textbf{Condition.} DINOv2 ViT-L/14 with registers, 1024 channels&
\textbf{Condition.} DINOv2 ViT-L/14 with 32 learned context registers, 1024 channels\\
\addlinespace[3pt]
\textbf{Backbone.}\par TrellisSparseStructureFlowModel\par 30 transformer blocks, hidden dim. 1536, 12 heads&
\textbf{Backbone.}\par ElasticSparseOccLatent\allowbreak Trellis2FlowModel\par 30 blocks, hidden dim. 1024, 16 heads&
\textbf{Backbone.} SparseFlowModel; 8 pooled layers followed by local sparse layers (20 total)\par
\textbf{Hidden dim.} 1024, 16 heads\\
\addlinespace[3pt]
\textbf{Attention.} RoPE; image cross-attention; QK RMSNorm for self- and cross-attention&
\textbf{Attention.} RoPE; QK RMSNorm for self- and cross-attention; shared modulation&
\textbf{Attention.} Windowed sparse attention, window size 32; RoPE; QK RMSNorm for self- and cross-attention\\
\addlinespace[3pt]
\textbf{MLP.} Ratio $=5.3334$; shared modulation&
\textbf{MLP.} Ratio $=5.3334$&
\textbf{MLP.} Ratio $=4$\\
\addlinespace[3pt]
\textbf{Prediction.} Latent velocity on the $16^3$ grid&
\textbf{Prediction.} Sparse latent velocity, 32 channels&
\textbf{Prediction.} Clean UDF values, $16^3$ per active block\\
\addlinespace[3pt]
\textbf{Output.} VAE-decoded occupancy on the $64^3$ block grid&
\textbf{Output.} Three-level VAE decoding produces the $S=8$ support mask ($512^3$ globally)&
\textbf{Output.} Explicit UDF field without a geometry decoder\\
\bottomrule
\end{tabularx}
\end{minipage}

\vspace{3pt}
The first two stages use VAEs to define compact latent targets for flow matching and freeze them before training their flow models. In Stage 1, the TRELLIS 2 sparse-structure VAE encodes the block layout into a dense 8-channel latent on a $16^3$ grid. The image-conditioned flow model predicts its latent velocity, and the frozen decoder produces occupancy on the $64^3$ block grid. In Stage 2, a separate sparse occupancy VAE encodes the $S=8$ support masks into 32-channel sparse latents. The mask-latent flow model generates these latents on the active block set, and the three-level decoder reconstructs the global $512^3$ support. Stage 3 does not use a geometry VAE: it directly predicts clean $16^3$ UDF values for each active block.

Stage 2's latent flow model uses a sparse, elastic transformer. Its input consists of sparse latent features and their associated coordinates; RoPE supplies positional information within the transformer. Stage 3 uses sparse pooling for global image-conditioned reasoning and windowed sparse attention for local UDF refinement. Its native $8^3$ support mask is upsampled and dilated to gate the stochastic field, while a max-pooled $4^3$ version conditions the transformer.

\section{Data Preparation Details}
Our dataset is constructed by combining several large-scale 3D repositories, including TexVerse, ObjaverseXL (from both Sketchfab and GitHub), ABO, and HSSD. As shown in Table~\ref{tab5}, the resulting training set comprises a diverse collection of 3D shapes with substantial variability in geometry and category coverage.

Overall, the training set contains 679,174 shapes. For evaluation, we use the Toys4k dataset, which includes 3,229 high-quality 3D assets. This split ensures no overlap between training and evaluation data, allowing for a reliable assessment of the model's generalization ability. Following the large-scale 3D asset preparation protocols in recent 3D generation works, we build a fully automated pipeline to convert raw 3D assets into paired image conditions and sparse geometry supervision. The pipeline consists of four stages: metadata construction, conditional view rendering, image-feature encoding, and sparse block-UDF extraction.

\clearpage
\begin{minipage}{\linewidth}
\centering
\renewcommand{\arraystretch}{1.06}\tabcap{5}{Dataset composition.}
\begin{tabular*}{.65\linewidth}{@{\extracolsep{\fill}}lr@{}}
\toprule
\textbf{Source}&\textbf{Shape Available}\\
\midrule
TexVerse&268,135\\
ObjaverseXL (Sketchfab)&168,307\\
ObjaverseXL (GitHub)&231,577\\
ABO&4,485\\
HSSD&6,670\\
\midrule
\textbf{Training set total}&\textbf{679,174}\\
Toys4k (evaluation)&3,229\\
\bottomrule
\end{tabular*}
\end{minipage}

\subsection{Asset Indexing and Metadata Construction}
We begin from a collection of raw 3D assets in common formats, including .glb, .gltf, .fbx, .blend, and .obj. For each asset, we compute a SHA256 hash over the original file content and use it as the unique instance identifier. The metadata table stores this identifier together with the processing status fields needed by later stages.

This hash-based indexing provides a stable mapping between the processed supervision and the original assets, independent of naming conventions. During incremental preprocessing, existing entries are preserved and newly discovered assets are appended. When preprocessing is distributed across multiple jobs, per-job metadata shards are merged by grouping entries with the same SHA256 identifier and keeping the latest valid processing status, yielding a single canonical metadata table.

\subsection{Conditional Rendering}
For each indexed asset, we render a set of image conditions using Blender. The rendering script imports the original asset, removes hidden objects, converts all visible geometry to meshes, triangulates the geometry, and normalizes the scene into a unit cube centered at the origin. The resulting normalized geometry is then passed to the later geometry-encoding stage.

By default, we render $V=8$ RGBA views per asset at $1024\times 1024$ resolution. To make the image-conditioned model robust to natural object photographs, camera poses are sampled with a bias toward product-like front-facing views while retaining viewpoint diversity. Specifically, for each asset we deterministically seed the camera sampler using the SHA256 hash. For 70\% of the views, the yaw angle is sampled from a truncated Gaussian centered at the front direction, clipped to $\pm60^\circ$, and the pitch angle is sampled around $37.5^\circ$ and clipped to $[20^\circ,50^\circ]$. The remaining views are sampled on the upper hemisphere using a low-discrepancy Hammersley sequence. The camera field of view is randomly sampled in the range $[30^\circ,50^\circ]$ by sampling the corresponding camera radius.

For each asset, we keep the rendered RGBA views together with the corresponding camera intrinsics/extrinsics and the normalized mesh geometry. An instance is marked as successfully rendered only if the required number of views and camera metadata are both present. This strict validation avoids stale entries when some renders are missing or incomplete, and failed or timed-out Blender jobs can be resumed safely.

\subsection{Image Condition Feature Encoding}
After rendering, we optionally pre-compute image condition features for all assets with successful conditional renders. For each rendered RGBA image, we follow the same preprocessing used during online training: we crop the object using the non-empty alpha bounding box, enlarge the crop by a factor of 1.2, resize it to $518\times518$, and premultiply the RGB channels by the alpha mask. The resulting image is normalized with ImageNet statistics and passed through a pretrained DINOv2 ViT-L/14-reg encoder.

For each view, we store the normalized patch-token feature
\[
 \mathbf c_v\in\mathbb R^{1369\times1024},
\]
corresponding to the $37\times37$ patch grid produced from a $518\times518$ input image. The metadata table is updated with a boolean flag indicating whether DINOv2 condition features have been successfully encoded. These offline features reduce data-loading overhead during training and ensure that training and evaluation use identical image preprocessing.

\clearpage
\begin{minipage}{\linewidth}
\centering
\setlength{\tabcolsep}{0pt}
\begin{tabular*}{\linewidth}{@{\extracolsep{\fill}}cccc@{}}
\textbf{GT} & \textbf{Block-UDF} & \textbf{TRELLIS.2 (O-Voxel)} & \textbf{TRELLIS}\\[5pt]
\includegraphics[width=.233\linewidth]{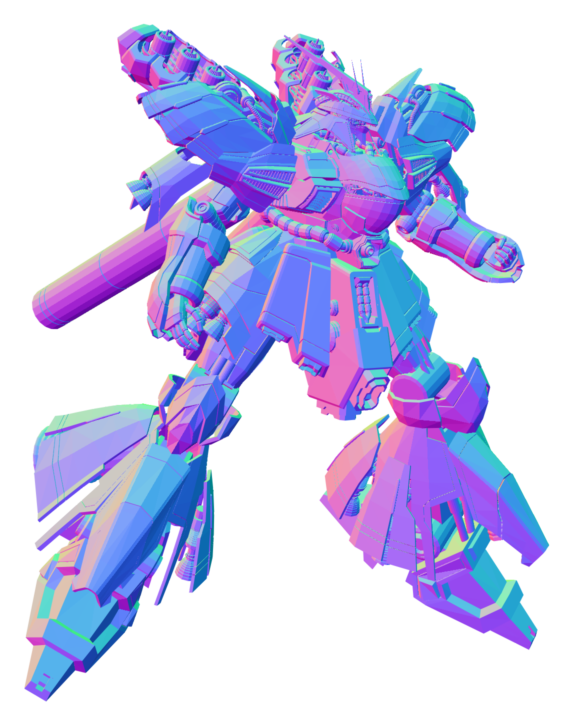}&
\includegraphics[width=.233\linewidth]{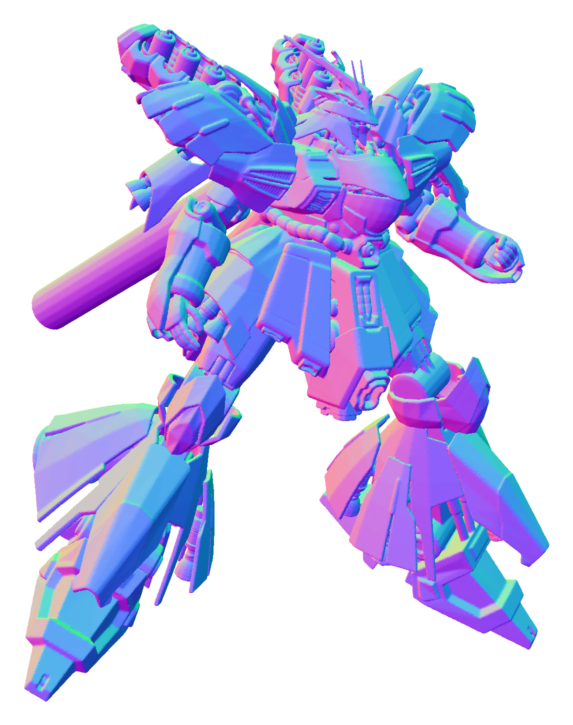}&
\includegraphics[width=.233\linewidth]{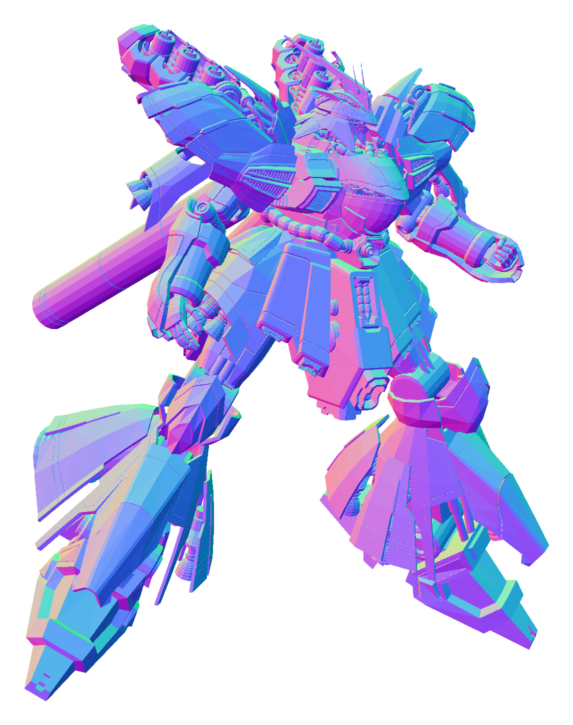}&
\includegraphics[width=.233\linewidth]{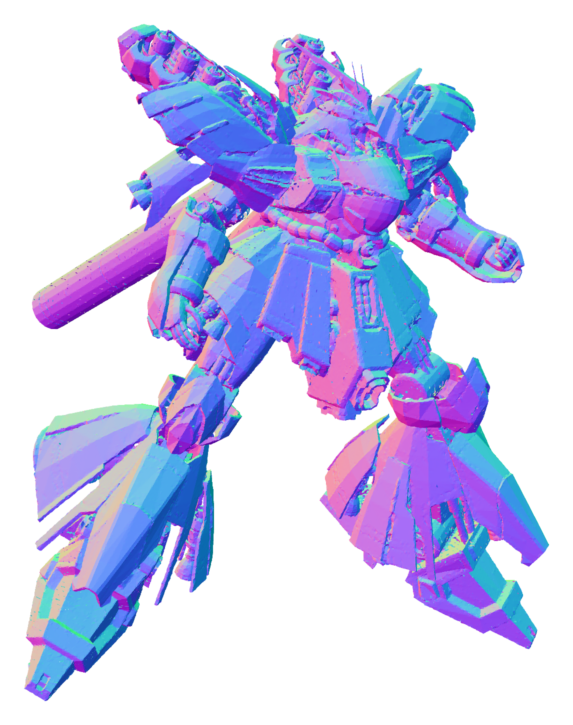}\\
\end{tabular*}
\figcap{6}{Representation comparison of ground truth, Block-UDF, TRELLIS.2 (O-Voxel), and TRELLIS.}
\end{minipage}

\papertext\setlength{\parskip}{4pt}
\subsection{Sparse Block-UDF Geometry Encoding}
To obtain geometry supervision, we convert each normalized mesh.ply into a sparse block-based unsigned distance representation. The representation is defined on a coarse $64^3$ grid. We first detect active blocks by querying the unsigned distance from each block center to the mesh surface. A block is considered active if its center distance is below a conservative threshold proportional to the block diagonal:
\[
 d(\mathbf x)\leq 1.1\cdot\frac{\sqrt{3}}{2N},\qquad N=64.
\]
This identifies blocks that potentially intersect or lie near the object surface. For each active block, we sample a local unsigned distance field on a dense $16^3$ lattice. Adjacent blocks share boundary samples by using 15 inner intervals per block, giving an effective global sampling resolution of
\[
 R=64\times15=960.
\]
Let $\Delta=1/R$ be the global voxel size. We truncate the unsigned distance to five global voxels and normalize it to $[0,1]$:
\[
 u(\mathbf x)=\operatorname{clip}\left(\frac{d(\mathbf x)}{5\Delta},0,1\right).
\]
Only surface blocks whose minimum normalized UDF value is below the surface threshold are retained. In our implementation, the marching-cubes isovalue is set to 0.2, corresponding to one global voxel in normalized UDF space, and the surface retention threshold is set to 0.4.

For each retained block $i$, we store its integer coordinate
$\mathbf p_i\in\{0,\ldots,63\}^3$
and its local UDF feature
$\mathbf u_i\in[0,1]^{16^3}$.
In addition, we derive a per-block binary support mask. The $16^3$ UDF samples are partitioned into $8^3$ sub-cells, and a sub-cell is marked active if any contained UDF sample lies below the surface threshold. This gives
$\mathbf m_i\in\{0,1\}^{8^3}$,
which is decoded by Stage 2 and subsequently used by Stage 3 for both conditioning and fine-grid gating.

The final block representation of an asset is
\[
 \B=\{(\mathbf p_i,\mathbf u_i,\mathbf m_i)\}_{i=1}^{L},
\]
where $L$ is the number of retained surface blocks. Coordinates are stored as 32-bit integers, local UDF features are stored in \texttt{float16} to reduce disk usage, and support masks are stored as \texttt{float32} binary arrays. The metadata table is updated with the number of retained blocks and a success/failure status for each asset.

For efficiency, UDF queries are accelerated with a GPU BVH when available. If the input mesh contains more than one million faces, we simplify it for BVH construction to avoid excessive memory usage and stack overflows during distance queries. The processing script supports rank/world-size sharding and can therefore be launched as independent jobs over large datasets.

\clearpage
\fontsize{10.6}{13.2}\selectfont
\subsection{Quality Control and Resumability}
Each stage is designed to be resumable. Rendering is skipped only when all expected images and camera metadata are present; feature encoding is skipped when all view features already exist; and geometry encoding is skipped when the compressed block file contains all required arrays. Optionally, assets can be filtered by aesthetic score when such annotations are available. This filtering removes visually poor or overly simplistic assets and improves the geometric and visual diversity of the final training set.

Overall, the resulting dataset provides, for each valid 3D asset, a stable identifier, the original asset path, multi-view image prompts, DINOv2 image features, a normalized mesh, and a sparse high-resolution block-UDF representation. This format follows the spirit of recent sparse structured 3D latent pipelines while adapting the preprocessing to our block-based geometry representation.

\section{Training Details}
We use DINOv2 image tokens for all stages, but the generated variables and prediction parameterizations differ. Stages 1 and 2 generate VAE latents with velocity prediction, whereas Stage 3 predicts clean UDF values directly.

\textbf{Stage 1: block-layout latent flow.}\enspace The pretrained sparse-structure VAE is frozen. Let $\mathbf a_0\in\mathbb R^{16^3\times 8}$ denote its channel-wise normalized posterior mean for the block layout. We sample $s\sim\mathcal U(0,1)$ and $\bm{\eps}\sim\mathcal N(\mathbf 0,\mathbf I)$, and construct
\begin{equation}
 \mathbf a_s=(1-s)\mathbf a_0+\big[\sigma_{\min}+(1-\sigma_{\min})s\big]\,\bm{\eps}.
\end{equation}
The structure model predicts the latent velocity $(1-\sigma_{\min})\bm{\eps}-\mathbf a_0$:
\begin{equation}
 \Lcal_{\rm stage1}=\mathbb E_{s,\bm{\eps}}\left[\left\|v^{\rm blk}_{\theta}(\mathbf a_s,s,\mathbf c)-\big((1-\sigma_{\min})\bm{\eps}-\mathbf a_0\big)\right\|_2^2\right].
\end{equation}
At inference, we integrate from $s=1$ to $s=0$, denormalize the sampled latent, and decode it with the frozen VAE. Thresholding the decoded $64^3$ occupancy gives the active block set $\B$.

\textbf{Stage 2: mask-latent flow.}\enspace Stage 2 first trains a sparse occupancy VAE for the native $S^3=8^3$ support masks. The encoder uses three spatial downsampling stages and produces a 32-dimensional Gaussian latent at each retained coarse coordinate. Its objective is
\begin{equation}
 \Lcal_{\rm VAE}=\lambda_{\rm sub}\Lcal_{\rm sub}+\lambda_{\rm rec}\Lcal_{\rm rec}+\lambda_{\rm KL}\Lcal_{\rm KL},
\end{equation}
where $\Lcal_{\rm sub}$ supervises the eight child occupancies at each subdivision level, $\Lcal_{\rm rec}$ supervises the final support logits, and $\Lcal_{\rm KL}$ regularizes the posterior. Ground-truth subdivision is used for VAE training; predicted subdivision is used at inference.

After training, the occupancy VAE is frozen. Let $\mathbf z_0$ be the channel-wise normalized posterior mean on the active block set. Using the same noise convention as Stage 1,
\begin{equation}
 \mathbf z_s=(1-s)\mathbf z_0+\big[\sigma_{\min}+(1-\sigma_{\min})s\big]\,\bm{\eps},
\end{equation}
and the sparse transformer is trained with
\begin{equation}
 \Lcal_{\rm stage2}=\mathbb E_{s,\bm{\eps}}\left[\left\|v^{\rm mask}_{\theta}(\mathbf z_s,s,\mathbf c;\B)-\big((1-\sigma_{\min})\bm{\eps}-\mathbf z_0\big)\right\|_2^2\right].
\end{equation}
Euler integration from $s=1$ to $s=0$ yields a sparse latent sample, which is denormalized and hierarchically decoded into the $8^3$ support mask for each active block.

\clearpage
\papertext
\textbf{Stage 3: support-conditioned clean-UDF prediction.}\enspace For each active block, Stage 3 directly predicts $\mathbf u_b\in[0,1]^{D^3}$ with $D=16$. The decoded $8^3$ support mask has two roles. A $2^3$ max-pooling operation gives the compact $4^3$ conditioning mask
\begin{equation}
 \mathbf m^{\rm cond}_b=\operatorname{MaxPool}_{2^3}(\mathbf m_b),
\end{equation}
while nearest-neighbor upsampling followed by dilation gives the fine-grid gate
\begin{equation}
 \mathbf q_b=\operatorname{Dilate}\left(\operatorname{Up}_{16^3}(\mathbf m_b)\right)\in\{0,1\}^{16^3}.
\end{equation}
The dilation retains a small neighborhood around the decoded support, covering thin structures, high-curvature regions, and shared block boundaries.

Using $t=0$ for noise and $t=1$ for data, we construct
\begin{equation}
 \mathbf x_{t,b}=\mathbf q_b\odot\big[t\mathbf u_b+(1-t)\bm{\eps}_{u,b}\big]+(1-\mathbf q_b)\odot\ones,\qquad
 \bm{\eps}_{u,b}\sim\mathcal N(\mathbf 0,\sigma_u^2\mathbf I).
\end{equation}
Thus, unsupported samples remain fixed at the normalized far-field value 1. The network predicts the clean UDF $\hat{\mathbf u}_b$ rather than velocity. Its voxelwise residual is
\begin{equation}
 e_{b,j}=q_{b,j}\left(\frac{\hat u_{b,j}-u_{b,j}}{\max(1-t,0.05)}\right)^2.
\end{equation}
We use the final timestep-shift setting $\mu=-0.8$. We aggregate this residual over the marching-cubes, near-surface, and far-field bands:
\begin{equation}
 \Lcal_{\rm udf}^{(b)}=\lambda_{\rm mc}\bar e_{\Omega_{\rm mc}}+\lambda_{\rm near}\bar e_{\Omega_{\rm near}}+\lambda_{\rm far}\bar e_{\Omega_{\rm far}},
\end{equation}
where gated-out samples contribute zero. The final objective is
\begin{equation}
 \Lcal_{\rm stage3}=\lambda_{\rm flow}\,\mathbb E_b\big[w^{\rm comp}_b\,\Lcal_{\rm udf}^{(b)}\big]+\lambda_{\rm normal}\Lcal_{\rm normal},
\end{equation}
where $w^{\rm comp}_b$ upweights locally complex geometry and $\Lcal_{\rm normal}$ supervises UDF gradients in the near-surface band.

At inference, Stage 3 integrates the clean prediction from t = 0 to t = 1 with Heun correction, reapplies the gate after every update, and uses the final clean prediction. Shared block vertices are averaged before sparse marching cubes at isovalue $1/\kappa$, followed by mesh cleanup and normal-aware smoothing. Classifier-free guidance is applied to the image-conditioned predictions.

\section{More Experiments}
\textbf{Material extraction and texture inference with Stage 3.}\enspace Beyond geometry generation, the Stage 3 model can be reused as a local appearance-aware predictor once geometry has been fixed. In our preliminary PBR experiments, we keep the sparse block layout and the Stage 2 support mask unchanged, and replace the scalar UDF target with per-voxel material attributes.

The training data are constructed directly from a textured mesh. We first detect active blocks using the same geometric UDF pipeline as in geometry generation,
\begin{equation}
 \B_{\rm surf}=\{b\mid\min(\mathbf u_b)<\tau_{\rm surf}\}.
\end{equation}
For each retained block, we evaluate a dense near-surface indicator on the fine lattice,
\begin{equation}
 r_b(v)=\ones\left[u_b(v)<\tau_{\rm surf}\right],\qquad v\in\{1,\ldots,D^3\},
\end{equation}
and only sample material values on voxels inside this narrow band. For a voxel center $\mathbf x_{b,v}$, we query the closest surface point on the original textured mesh, interpolate its UV coordinate barycentrically, and bilinearly sample the corresponding material textures. This produces a dense PBR target
\begin{equation}
 \mathbf p_b(v)=\begin{cases}\Pi(\mathbf x_{b,v}),&r_b(v)=1,\\
 \mathbf p_{\rm def},&r_b(v)=0,\end{cases}
\end{equation}
where $\Pi(\cdot)$ denotes closest-surface texture/material sampling and $\mathbf p_{\rm def}$ is the default far-field PBR value. In our implementation, the stored channels follow the order base color (3), metallic (1), roughness (1), and alpha (1).

\clearpage
To remain compatible with the Stage 3 sparse conditioning path, we also derive a coarse support mask by pooling the dense UDF field, while the dense PBR tensor is quantized and stored blockwise. Training then reuses the same sparse Stage 3 backbone as geometry refinement, except that the regression target is now the PBR tensor rather than the UDF.

\begin{minipage}{\linewidth}
\fontsize{10}{12.4}\selectfont
\hrule height .7pt
\vspace{4pt}
\textbf{Algorithm 1}\quad Mesh-to-block PBR target construction\par
\vspace{3pt}\hrule\vspace{4pt}
\textbf{Require:} Textured mesh $\mathcal M$; optional shape blocks $\mathbf f_{\rm shape}=\{\mathbf C,\mathbf U\}$\\
\textbf{Ensure:} PBR blocks $\mathbf f_{\rm pbr}=\{\mathbf C,\mathbf m_{\rm pbr},\mathbf P_{\rm pbr}\}$
\begin{enumerate}[leftmargin=2.1em,label={\footnotesize\arabic*:},itemsep=.7pt,topsep=3pt]
\item $\mathbf d_{\rm pbr}\gets [0.5,0.5,0.5,0.0,0.5,1.0]$
\item build a BVH over the mesh triangles of $\mathcal M$
\item \textbf{if} $\mathbf f_{\rm shape}$ is not provided \textbf{then}
\item \quad detect active blocks $\mathbf C$ on the $64^3$ grid and compute block UDFs $\mathbf U$ on the $16^3$ lattice
\item \textbf{end if}
\item \textbf{for all} active blocks $b\in\mathbf C$ \textbf{do}
\item \quad initialize dense local PBR tensor $\mathbf D_b\gets\mathbf d_{\rm pbr}$ on $16^3$
\item \quad define the near-surface mask $\mathbf M_b\gets \mathbf 1[\mathbf U[b]<\tau_{\rm surf}]$
\item \quad \textbf{for all} voxels $s$ with $\mathbf M_b[s]=1$ \textbf{do}
\item \qquad $\mathbf x\gets\operatorname{BlockLocalToWorld}(b,s)$
\item \qquad $(f,\beta)\gets\operatorname{BVHNearestFace}(\mathcal M,\mathbf x)$
\item \qquad $\mathbf u\gets\operatorname{InterpolateUV}(f,\beta)$ and query the corresponding material
\item \qquad $\mathbf D_b[s]\gets[c_r,c_g,c_b,m,r,a]$
\item \quad \textbf{end for}
\item \quad \textbf{for all} coarse cells $q$ on the $8^3$ lattice \textbf{do}
\item \qquad $\Omega_q\gets$ the corresponding $2\times2\times2$ voxels in $\mathbf D_b$
\item \qquad \textbf{if} $\exists\,s\in\Omega_q$ with $\mathbf M_b[s]=1$ \textbf{then}
\item \qquad\quad $\mathbf P_{\rm pbr}[b,q]\gets\operatorname{Average}\{\mathbf D_b[s]\mid s\in\Omega_q,\ \mathbf M_b[s]=1\}$
\item \qquad\quad $\mathbf m_{\rm pbr}[b,q]\gets 1$
\item \qquad \textbf{else}
\item \qquad\quad $\mathbf P_{\rm pbr}[b,q]\gets\mathbf d_{\rm pbr}$ and $\mathbf m_{\rm pbr}[b,q]\gets 0$
\item \qquad \textbf{end if}
\item \quad \textbf{end for}
\item \textbf{end for}
\item \textbf{return} $\{\mathbf C,\operatorname{Flatten}(\mathbf m_{\rm pbr}),\operatorname{Flatten}(\operatorname{Quantize255}(\mathbf P_{\rm pbr}))\}$
\end{enumerate}
\hrule height .7pt
\end{minipage}

Algorithm 1 summarizes the mesh-to-block PBR target construction used in these supplementary experiments.

Figure~\ref{fig7} shows representative examples. In each pair, the left object is the extracted geometry without appearance, while the right object uses material channels predicted by the reused Stage 3 model. Although this experiment is still preliminary and does not yet constitute a full end-to-end texturing pipeline, it demonstrates that the fine-stage representation already captures sufficiently rich local context to support texture and material inference in addition to geometry refinement.

\textbf{Additional qualitative mesh cases.}\enspace To further illustrate the diversity and geometric quality of meshes generated by GRAVER, we include additional qualitative cases in Figure~\ref{fig9}. These examples provide a broader visual sample across different object categories and local geometric structures.

\clearpage
\begin{minipage}{\linewidth}
\centering
\includegraphics[width=.89\linewidth]{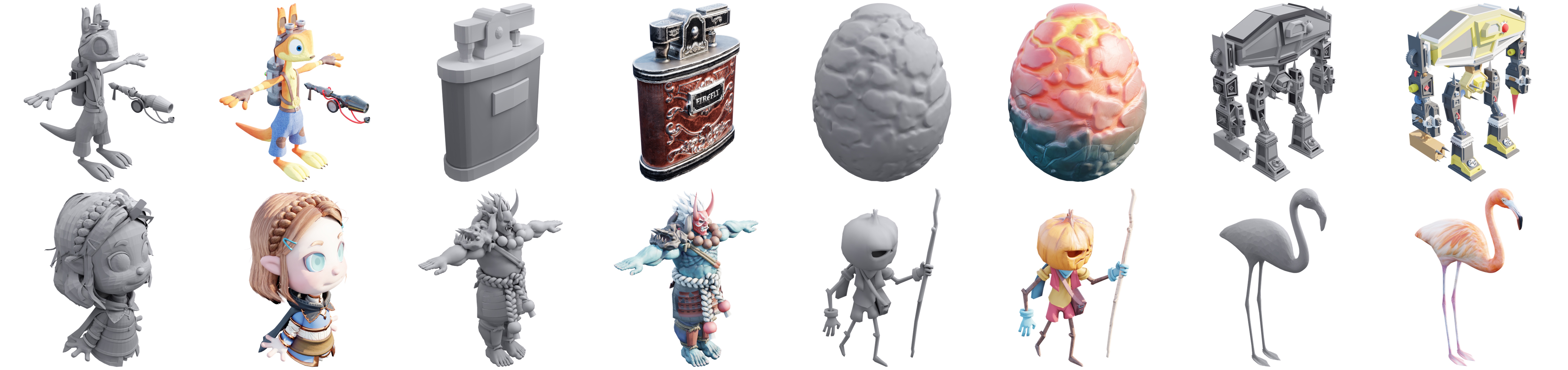}\par\vspace{2pt}
\includegraphics[width=.89\linewidth]{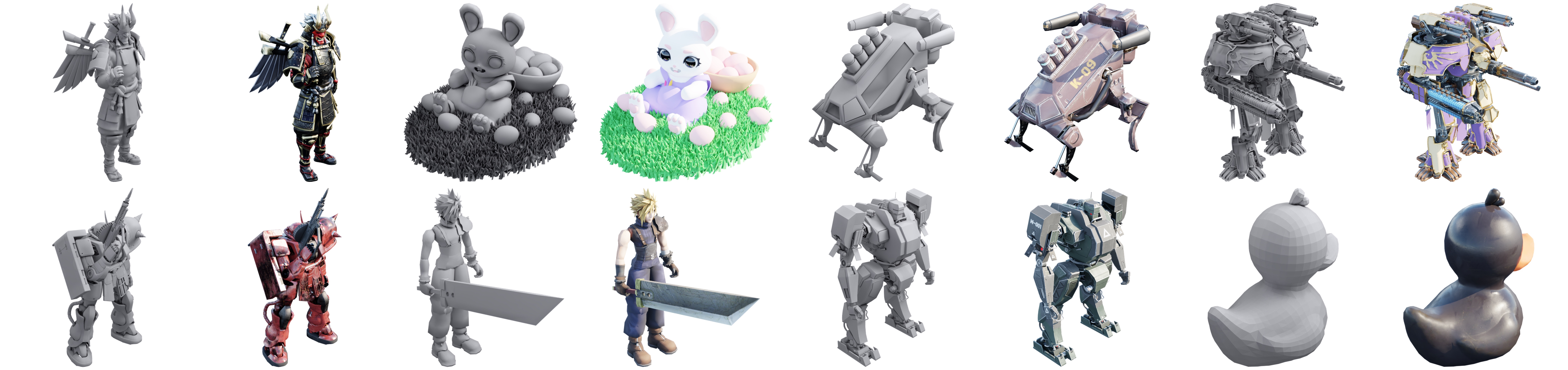}\par\vspace{2pt}
\includegraphics[width=.89\linewidth]{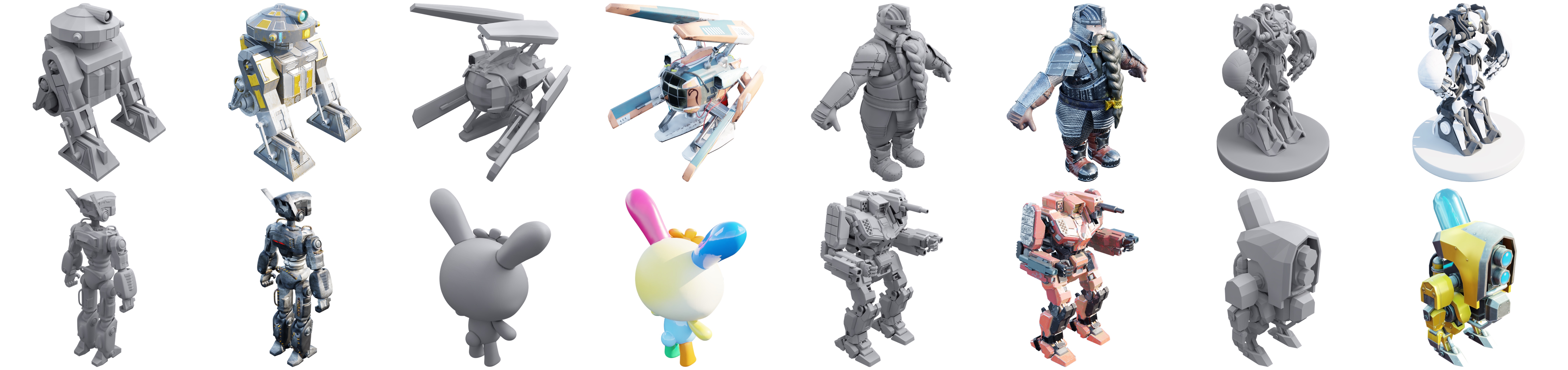}
\figcap{7}{Supplementary qualitative PBR cases for material extraction and texture inference with the reused Stage 3 model. In each composite, textured predictions are paired with their corresponding geometry-only counterparts. Part I.}
\end{minipage}
\par\vspace{4pt}
\begin{minipage}{\linewidth}
\centering
\includegraphics[width=.89\linewidth]{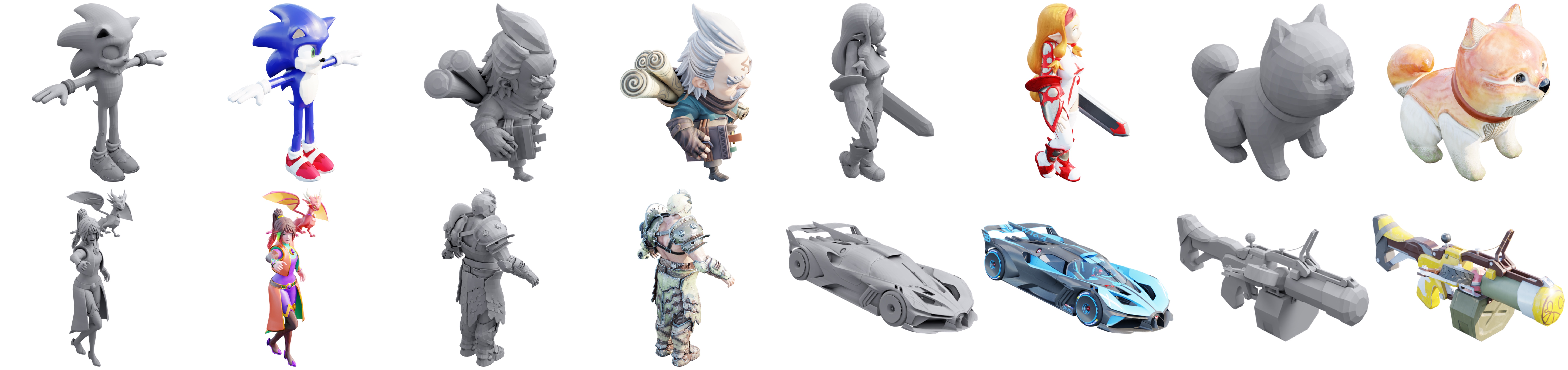}\par\vspace{2pt}
\includegraphics[width=.89\linewidth]{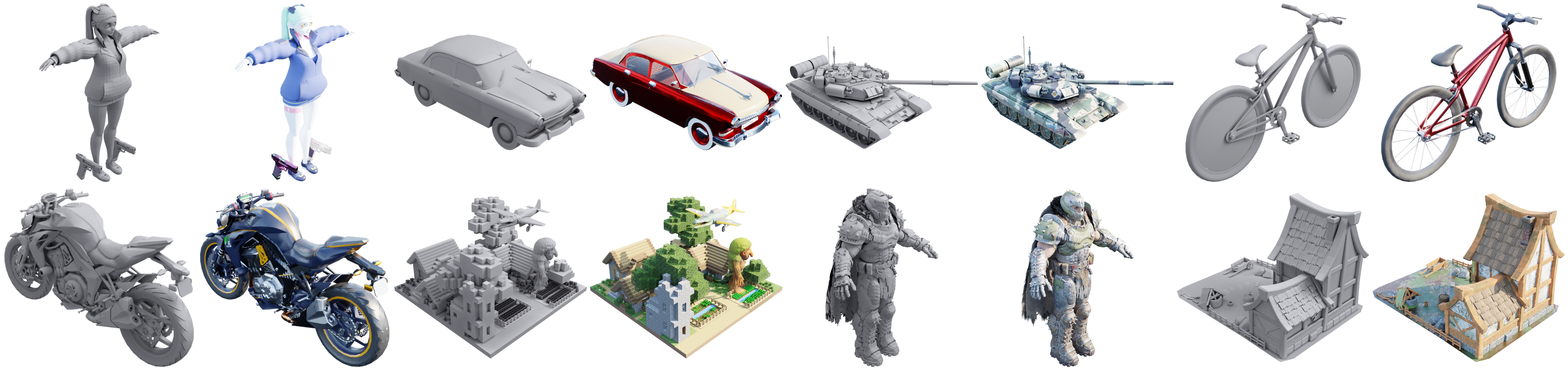}\par\vspace{2pt}
\includegraphics[width=.89\linewidth]{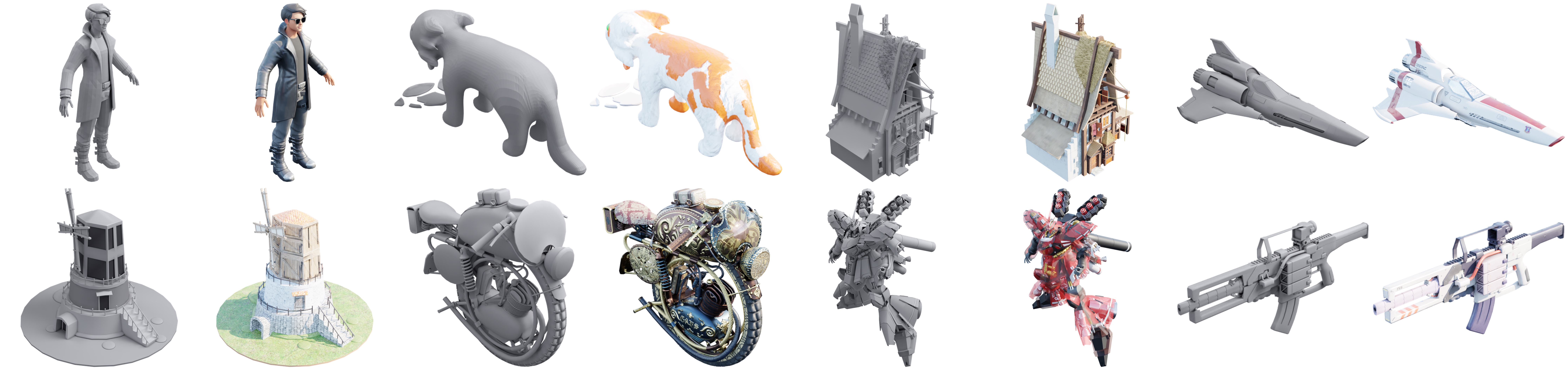}
\captionsetup{width=.75\linewidth,justification=centering}
\figcap{8}{Supplementary qualitative PBR cases for material extraction and texture inference with the reused Stage 3 model. Part II.}
\end{minipage}

\clearpage
\begin{minipage}{\linewidth}
\centering
\scalebox{1}[-1]{\includegraphics[width=.935\linewidth]{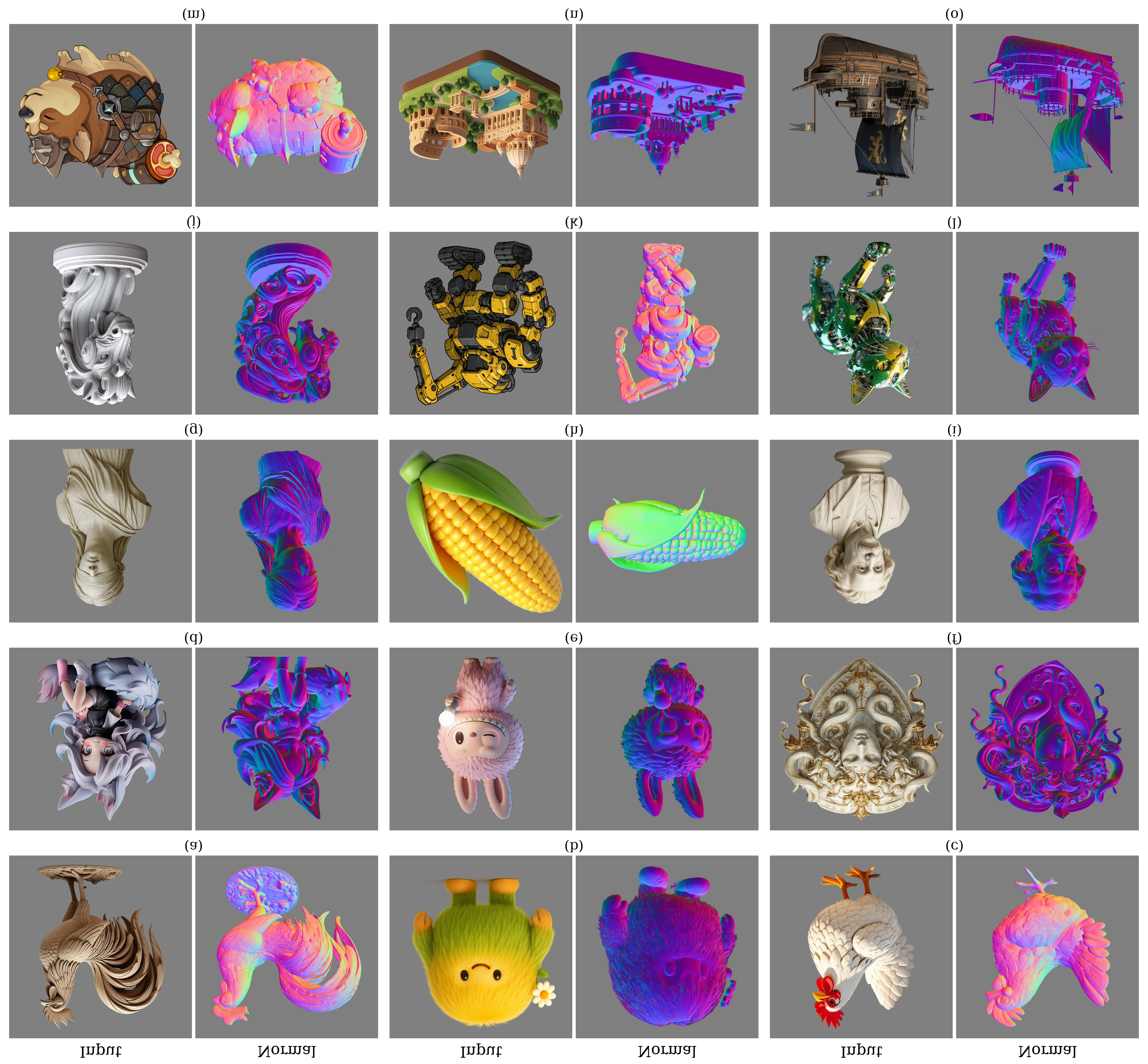}}\par\vspace{5pt}
\scalebox{1}[-1]{\includegraphics[width=.935\linewidth]{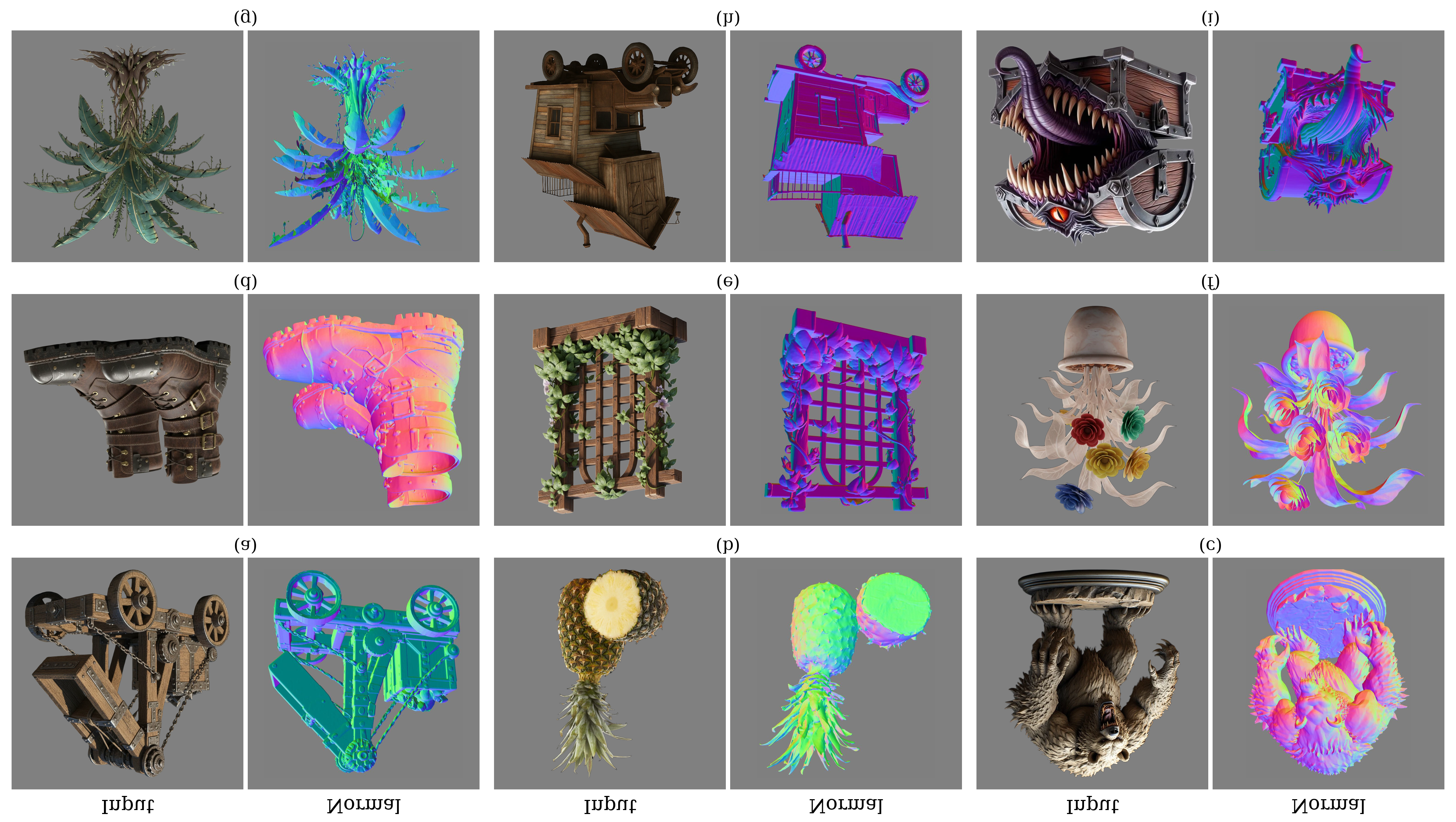}}
\figcap{9}{Additional supplementary qualitative mesh cases produced by GRAVER. Part I.}
\end{minipage}\par

\end{document}